\documentclass[letterpaper]{article} %
\usepackage[]{aaai2027}  %
\usepackage[hyphens]{url}  %
\usepackage{graphicx} %
\usepackage{natbib}  %
\usepackage{caption} %
\usepackage{booktabs}

\newcommand{\papertitle}{Learning Structurally Terminating Indexical Policies with LLMs}
\title{\papertitle}
\author{
    Dominik Drexler\textsuperscript{\rm 1},
    Simon St{\aa}hlberg\textsuperscript{\rm 2},
    Blai Bonet\textsuperscript{\rm 3}
}
\affiliations{
    \textsuperscript{\rm 1}Link{\"o}ping University, Link{\"o}ping, Sweden\\
    \textsuperscript{\rm 2}RWTH Aachen University, Aachen, Germany\\
    \textsuperscript{\rm 3}Universidad Simón Bolívar, Caracas, Venezuela\\
    dominik.drexler@liu.se, simon.stahlberg@gmail.com, bonetblai@gmail.com
}

\usepackage{amsmath,amssymb,amsthm}
\usepackage{algorithm}
\usepackage[indLines=false,commentColor=black]{algpseudocodex}
\usepackage{array}
\usepackage{booktabs}
\usepackage{nicefrac}
\usepackage{xspace}
\usepackage{enumitem}

\usepackage{tcolorbox}
\tcbset{
    sharp corners,
    colback = white,
    before skip = 0.2cm,    %
    after skip = 0.5cm      %
}                           %
\newtcolorbox{simplebox}{
    boxrule = .5pt,
    colframe = black, %
    left = 0mm,
    right = 0mm,
    top = 1mm,
    bottom = 0mm,
}

\usepackage{listings}
\lstdefinestyle{source}{
    basicstyle = \ttfamily\scriptsize,
    columns = fullflexible,
    keepspaces = true,
    breaklines = true,
    postbreak = \mbox{$\hookrightarrow$\space},
    frame = single,
    framesep = 4pt,
    xleftmargin = 4pt,
    xrightmargin = 4pt,
    literate = {—}{{---}}1,
}
\newcommand{\sourcefile}[2]{%
  \lstinputlisting[style=source, title={\footnotesize\texttt{\detokenize{#2}}}]{supplementary/#1/\detokenize{#2}}}

\usepackage[appendix=append, bibliography=separate]{apxproof}

\newcounter{apxsectioncounter}
\newcounter{apxsubsectioncounter}[apxsectioncounter]

\usepackage{needspace}
\makeatletter
\newcommand{\apxsection}[1]{%
  \refstepcounter{apxsectioncounter}
  \par\needspace{14\baselineskip}%
  \vspace{2em}%
  \noindent\textbf{\Large S\arabic{apxsectioncounter} \quad #1}%
  \par\vspace{1em}%
  \@afterheading%
}
\newcommand{\apxsubsection}[1]{%
  \refstepcounter{apxsubsectioncounter}
  \par\needspace{8\baselineskip}%
  \vspace{2em}%
  \noindent\textbf{\large S\arabic{apxsectioncounter}.\arabic{apxsubsectioncounter} \quad #1}%
  \par\vspace{1em}%
  \@afterheading%
}
\makeatother

\usepackage{tikz}
\usepackage{pgfplots}
\usepgfplotslibrary{statistics}
\pgfplotsset{compat=1.17}
\usetikzlibrary{patterns}
\usetikzlibrary{arrows}
\usetikzlibrary{arrows.meta}
\usetikzlibrary{graphs,graphs.standard,calc}
\usetikzlibrary{shapes,snakes,decorations}
\usetikzlibrary{positioning}
\usetikzlibrary{matrix}
\usetikzlibrary{fit}

\usepackage{graphicx}
\usepackage{multirow}
\usepackage{microtype}
\usepackage{tangocolors}

\usepackage{longtable}
\usepackage[strings]{underscore}
\newenvironment{compacttable}
  {\begingroup\footnotesize\setlength{\tabcolsep}{3pt}}
  {\endgroup}

\newcommand{\sem}[1]{\left(#1\right)^{\interpretation}}
\newcommand{\code}[1]{\texttt{#1}}
\newcommand{\meta}[1]{\ensuremath{\langle #1\rangle}}

\newcommand{\Omit}[1]{}

\newcommand{\defined}[1]{\emph{#1}}

\newtheoremrep{theorem}{Theorem}
\newtheoremrep{lemma}[theorem]{Lemma}
\newtheoremrep{corollary}[theorem]{Corollary}
\newtheoremrep{definition}[theorem]{Definition}

\newtheorem{apxdefinition}{Definition}

\newtheorem{apxlemma}[apxdefinition]{Lemma}

\newcommand{\inlinecite}[1]{\citet{#1}}
\newcommand{\suppcite}[1]{\citep[#1]{drexler-et-al-zenodo2027b}}
\newcommand{\tup}[1]{\ensuremath{\langle #1 \rangle}\xspace}
\newcommand{\set}[1]{\ensuremath{\{ #1 \}}\xspace}

\newcommand{\bracket}[1]{\ensuremath{[\![ #1 ]\!]}\xspace}

\newcommand{\naturals}{\ensuremath{\mathbb{N}}\xspace}

\newcommand{\task}{\ensuremath{\tau}\xspace}
\newcommand{\domain}{\ensuremath{\mathcal{D}}\xspace}
\newcommand{\problemclass}{\ensuremath{\mathcal{Q}}\xspace}

\newcommand{\states}{\ensuremath{S}\xspace}

\newcommand{\goalstates}{\ensuremath{\states_{\goal}}\xspace}
\newcommand{\predicates}{\ensuremath{\mathcal{P}}\xspace}
\newcommand{\predicate}{\ensuremath{P}\xspace}
\newcommand{\atom}{\ensuremath{p}\xspace}

\newcommand{\actionschemas}{\ensuremath{\mathcal{A}}\xspace}

\newcommand{\objects}{\ensuremath{\mathcal{O}}\xspace}

\newcommand{\state}{\ensuremath{s}\xspace}

\newcommand{\goal}{\ensuremath{\mathcal{G}}\xspace}

\newcommand{\augmented}{\ensuremath{\bar\state}\xspace}
\newcommand{\StateX}[1]{\ensuremath{#1_{\mathrm{state}}}\xspace}
\newcommand{\Mode}[1]{\ensuremath{#1_{\mathrm{mode}}}\xspace}
\newcommand{\Reg}[1]{\ensuremath{#1_{\mathrm{reg}}}\xspace}

\newcommand{\interpretation}{\ensuremath{\mathfrak{A}}\xspace}
\newcommand{\universe}{\ensuremath{\Delta}\xspace}
\newcommand{\Concept}{\ensuremath{C}\xspace}
\newcommand{\Role}{\ensuremath{R}\xspace}
\newcommand{\Boolean}{\ensuremath{B}\xspace}
\newcommand{\Numerical}{\ensuremath{N}\xspace}

\newcommand{\atomic}{\ensuremath{A}\xspace}
\newcommand{\universalrole}{\ensuremath{U}\xspace}

\newcommand{\policy}{\ensuremath{\Pi}\xspace}
\newcommand{\register}{\ensuremath{\mathsf r}\xspace}
\newcommand{\registers}{\ensuremath{\mathsf R}\xspace}
\newcommand{\memorystates}{\ensuremath{M}\xspace}
\newcommand{\memorystate}{\ensuremath{m}\xspace}
\newcommand{\modes}{\ensuremath{M}\xspace}
\newcommand{\mode}{\ensuremath{m}\xspace}
\newcommand{\initialmemorystate}{\ensuremath{\memorystate_0}\xspace}
\newcommand{\policyrules}{\ensuremath{\mathcal R}\xspace}
\newcommand{\policyrule}{\ensuremath{r}\xspace}

\newcommand{\sieve}{\textsc{Sieve}\xspace}
\newcommand{\features}{\ensuremath{\Psi}\xspace}
\newcommand{\featurevocabulary}{\ensuremath{\Phi}\xspace}
\newcommand{\boolsort}{\ensuremath{\mathrm B}\xspace}
\newcommand{\numsort}{\ensuremath{\mathrm N}\xspace}
\newcommand{\feature}{\ensuremath{\phi}\xspace}
\newcommand{\booleanfeature}{\ensuremath{b}\xspace}
\newcommand{\numericalfeature}{\ensuremath{n}\xspace}
\newcommand{\featurecondition}{\ensuremath{C}\xspace}
\newcommand{\featureeffect}{\ensuremath{E}\xspace}

\newcommand{\valuations}{\ensuremath{\mathcal V}\xspace}
\newcommand{\valuation}{\ensuremath{\nu}\xspace}

\newcommand{\component}{\ensuremath{K}\xspace}

\newcommand{\mypolicygraph}[1]{\ensuremath{\mathcal{G}^{#1}}\xspace}
\newcommand{\G}{\ensuremath{\mathcal{G}}\xspace}

\newcommand{\pplus}{\raisebox{.15ex}{\footnotesize$\uparrow$}}
\newcommand{\mminus}{\raisebox{.15ex}{\footnotesize$\downarrow$}}

\newcommand{\EQ}[1]{\ensuremath{#1{\,=\,}0}\xspace}
\newcommand{\GT}[1]{\ensuremath{#1{\,>\,}0}\xspace}

\newcommand{\DEC}[1]{\ensuremath{#1\mminus}\xspace}
\newcommand{\INC}[1]{\ensuremath{#1\pplus}\xspace}
\newcommand{\UNK}[1]{\ensuremath{#1{?}}\xspace}

\newcommand{\prule}[2]{\ensuremath{#1 \mapsto #2}\xspace}
\newcommand{\idxRule}[4]{\ensuremath{#1\,{\mid\!\mid}\,\prule{#2}{#3}\,{\mid\!\mid}\, #4}\xspace}
\newcommand{\loadRule}[5]{\idxRule{#1}{#2}{\mathrm{Load}(#3,#4)}{#5}}
\newcommand{\doRuleEff}[6]{\idxRule{#1}{#2}{(#3(#4),#5)}{#6}}

\newcommand{\myconcept}{\ensuremath{\mathsf{C}}\xspace}
\newcommand{\myrole}{\ensuremath{\mathsf{R}}\xspace}

\newcommand{\lama}{\ensuremath{\text{LAMA}}\xspace}
\newcommand{\bfws}{\ensuremath{\text{BFWS}}\xspace}
\newcommand{\ip}{\ensuremath{\text{IP}}\xspace}
\newcommand{\numtasks}[1]{\small{(#1)}}

\newcommand{\colDomain}{\ensuremath{\text{Domain}}}
\newcommand{\colG}{\ensuremath{\text{G}}}
\newcommand{\colA}{\ensuremath{\text{A}}}
\newcommand{\colTag}{\ensuremath{\text{T}_{\text{ag}}}}
\newcommand{\colTnon}{\ensuremath{\text{T}_{\text{non}}}}
\newcommand{\colF}{\ensuremath{\text{F}}}
\newcommand{\colFC}{\ensuremath{\text{F}_{\text{C}}}}
\newcommand{\colFR}{\ensuremath{\text{F}_{\text{R}}}}
\newcommand{\colFB}{\ensuremath{\text{F}_{\text{B}}}}
\newcommand{\colFN}{\ensuremath{\text{F}_{\text{N}}}}
\newcommand{\colCmax}{\ensuremath{\text{C}_{\text{max}}}}
\newcommand{\colCsum}{\ensuremath{\text{C}_{\text{sum}}}}
\newcommand{\colQ}{\ensuremath{\text{M}}}
\newcommand{\colZC}{\ensuremath{\text{R}_{\text{C}}}}
\newcommand{\colZR}{\ensuremath{\text{R}_{\text{R}}}}
\newcommand{\colR}{\ensuremath{\text{R}}}
\newcommand{\colRD}{\ensuremath{\text{R}_{\text{D}}}}
\newcommand{\colRP}{\ensuremath{\text{R}_{\text{P}}}}
\newcommand{\colRL}{\ensuremath{\text{R}_{\text{L}}}}
\newcommand{\colMethod}{\ensuremath{\text{Method}}}
\newcommand{\colTST}{\ensuremath{\text{T}_{\text{ST}}}}
\newcommand{\colPv}{\ensuremath{\text{Pv}}}
\newcommand{\colEx}{\ensuremath{\text{Ex}}}
\newcommand{\colS}{\ensuremath{\text{S}}}
\newcommand{\colT}{\ensuremath{\text{T}}}
\newcommand{\colIE}{\ensuremath{\text{Rule elimination?}}}
\newcommand{\colSCC}{\ensuremath{\text{SCC?}}}
\newcommand{\colIECertified}{\ensuremath{\text{Elimination-certified}}}
\newcommand{\colTotalTime}{\ensuremath{\text{Time}}}

\begin{document}

\maketitle

\begin{toappendix}
  \begin{center}
    \vspace*{2em}
    {\LARGE Supplementary Material for\\[2pt] \papertitle\par}
    \bigskip
    {\large Dominik Drexler\textsuperscript{\rm 1}, Simon St{\aa}hlberg\textsuperscript{\rm 2}, Blai Bonet\textsuperscript{\rm 3}\par}
    \smallskip
    \textsuperscript{\rm 1}Link{\"o}ping University, Sweden\quad
    \textsuperscript{\rm 2}RWTH Aachen University, Germany\quad
    \textsuperscript{\rm 3}Universidad Sim{\'o}n Bol{\'\i}var, Venezuela
  \end{center}
  \setcounter{table}{0}
  \renewcommand{\thetable}{S\arabic{table}}

  \bigskip

  This appendix provides detailed definitions, algorithms, proofs, examples,
  and experimental details supporting the main paper. The main paper is
  self-contained; section pointers below provide optional supporting detail.
  The two embedded specifications in
  Section~S\ref{supp:implementation-specifications} reproduce the
  implementation-facing feature and module-program specifications. Their symbols are local to those
  specifications and are related to the paper's notation in the introductory
  text that precedes them.
\end{toappendix}

\begin{abstract}
Classical planning solves one task at a time, whereas generalized planning seeks one policy for a class of problems.
Indexical policies extend feature-based policies with registers that retain selected objects, or object pairs, and operating modes that encode multi-step control flow, but this expressiveness comes at the cost of more difficult learning tasks.
We formalize a conservative qualitative abstraction of indexical-policy executions and develop a hybrid verifier that decides structural termination in this abstraction.
Rather than constructing the full policy graph, the verifier eliminates rules that cannot recur indefinitely, decomposes the residual graph into strongly connected components, and analyzes each component using only its locally relevant features.
This can yield exponentially smaller graphs when recurrent components depend on substantially fewer features.
We integrate the verifier into a generator-adversary loop where an LLM proposes policies and symbolic counterexamples drive revision. 
The learning runs produced 27 distinct candidate policies, all decided by the finalized verifier, which certified all 15 final policies (for an equal number of benchmarks) and rejected six structurally nonterminating intermediate candidates.
The learned policies solve all 1,500 held-out tasks, compared with 1,263 for LAMA and 1,177 for BFWS under the same limits.
\end{abstract}

\begin{links}
  \link{Code, data, and supplementary material}{https://doi.org/10.5281/zenodo.24784529}
\end{links}

\section{Introduction}

Classical planning solves one problem at a time. Generalized planning seeks one policy for problems sharing a domain but varying in objects, initial states, and goals; such policies can generalize from small examples to larger tasks~\cite{jimenez-et-al-ker2019,frances-et-al-aaai2021}.
This requires an object-independent representation and guarantees beyond training.

Standard policies are constructed around state abstractions provided by features and transition abstractions provided by (feature-based) rules \cite{bonet-et-al-aaai2019,frances-et-al-aaai2021}.
Indexical policies \cite{bonet-et-al-icaps2024} augment them with registers that store objects, defining their indexical nature~\cite{chapman-aimag1989,agre-chapman-ras1990,ballard-et-al-bbs1997,finney-et-al-uai2002}, and operating modes to regulate the control flow.

In the Ferry domain, for example, a register stores the next car to be moved, while modes cycle through select, approach, board, cross, and unload phases.
Loading a car into the register does not affect the planning state, but it changes the features that define the next subgoals to achieve.
The operating modes activate/deactivate rules that solve the subgoals the car in the register while transitioning from one mode to the next.

Structural termination of a policy certifies that it cannot lead to cyclic behavior.
\sieve and rule elimination \cite{srivastava-et-al-aaai2011,drexler-et-al-jair2024} are two incomplete tests for structural termination of standard policies: the first is stronger than the second, but comes at an exponential rather than polynomial cost.
We extend the scope of these tests to indexical policies and integrate them into a hybrid test.

Prior work learns feature-based policies using SAT/ASP and greedy hitting-set solvers~\cite{bonet-et-al-aaai2019,frances-et-al-aaai2021,bonet:kr2025}, yet it is not clear how to extend such work to learn indexical policies.
LLMs have also been used to synthesize domain-general programs and policies, sometimes with refinement or soundness checks~\cite{silver-et-al-aaai2024,rossetti-et-al-icaps2024, chen-et-al-icaps2025wslm4plan,stein-et-al-icaps2026}, yet direct plan generation remains unreliable~\cite{valmeekam-et-al-neurips2023}.

In this paper, we develop a generator-adversary LLM-based workflow for learning indexical policies.
The LLM proposes candidate indexical policies for a given domain, while concrete execution probes and structural-termination tests provide refinement feedback.
The resulting workflow finds indexical policies for all 15 domains in the benchmark. Its policies solve all 1,500 held-out tasks of varying difficulty, more than the classical planners LAMA and BFWS.

The paper is organized as follows.
We review background on generalized policies and tests for structural termination; adapt these tests to indexical policies; describe the learning workflow; and conduct an extensive experimental evaluation.

\section{Background}

We borrow terminology and notation %
from \inlinecite{frances-et-al-aaai2021,bonet-et-al-icaps2024}.

\subsection{Planning and Features}

A \defined{classical planning task} (or task) is a pair $P=\tup{\domain,I}$ where the domain $\domain=\tup{\predicates,\actionschemas}$ contains predicates and
action schemas, and $I$ gives the objects $\objects$, initial state $\state_0$, and goal description $\goal$.
States are sets of ground atoms; applicable ground actions map states to successor states, and a plan is a sequence of ground actions that maps the initial state to a state satisfying $\goal$ (also a set of ground atoms).
A \defined{class of planning tasks} is a set \problemclass of tasks that share a common domain but may vary in objects, initial state, and goal.
The goal condition \goal is injected into the states for a task $P$ by considering ``goal versions'' $\predicate_g$ of each domain predicate \predicate where the ground atom $\predicate_g(\bar o)$ belongs to the resulting state iff $\predicate(\bar o)$ in \goal.
Hence, states in a problem identify the goal.

Each state \state is associated with a relational structure $\interpretation_\state$ that provides interpretations for the (domain and goal) predicates.
The universe $U$ of the structure is the set of objects in \state, and the interpretation of \predicate is the set of \predicate-grounded atoms in \state.

Description-logic expressions over the domain predicates and their goal versions denote sets of objects (\defined{concepts}) and sets of object pairs (\defined{roles})~\cite{baader-et-al-2003}.
Emptiness tests over these sets yield Boolean features, while cardinalities yield numerical features.
Distance features defined by concepts and roles also yield numerical features; a complete grammar is online \suppcite{\S S6.1}.

\subsection{Policies (Standard, Non-Indexical)}

Generalized planning seeks one policy for a problem class.
Related representations include logical generalized plans, imperative programs, pointer-based programs, and condition-action rules~\cite{srivastava-et-al-aij2011,segovia-et-al-aij2019, segovia-et-al-aij2024,chen-et-al-aaai2026}.
Features and qualitative rules can be learned from small examples~\cite{bonet-et-al-aaai2019,frances-et-al-aaai2021}; neural approaches learn policies with graph neural networks or policy gradients, without termination guarantees~\cite{groshev-et-al-icaps2018,stahlberg-et-al-kr2022,stahlberg-et-al-kr2023,aichmuller-et-al-lookahead2026}.

Let $\featurevocabulary$ be a vocabulary made of concepts, roles, Boolean and numerical features, and let $\features=\features_{\boolsort}\cup\features_{\numsort}$ be the sets of Boolean and numerical features in \featurevocabulary.
A qualitative rule, or simply a (standard) rule, over the features in \featurevocabulary has the form \prule{\featurecondition}{\featureeffect} where \featurecondition is the \defined{condition} and \featureeffect is the \defined{effect}.
The condition \featurecondition is a subset of expressions \booleanfeature and $\neg\booleanfeature$ for $\booleanfeature\in\features_{\boolsort}$, and \EQ{\numericalfeature} and \GT{\numericalfeature} for $\numericalfeature\in\features_{\numsort}$; the effect \featureeffect is a subset of expressions \booleanfeature, $\neg\booleanfeature$, and \UNK{\booleanfeature} for $\booleanfeature\in\features_{\boolsort}$, and $\INC{\numericalfeature}$, \DEC{\numericalfeature}, and \UNK{\numericalfeature} for $\numericalfeature\in\features_{\numsort}$.
For example, \prule{\set{\neg H,\GT{n}}}{\set{H,\DEC{n}}} is a rule over the Boolean feature $H$ and the numerical feature $n$.
A policy \policy over \featurevocabulary is a (finite) subset of such rules.
In this definition, only features (Boolean and numerical) contribute; concepts and roles manifest in the indexical policies below.

A state transition $(\state,\state')$ is \defined{compatible} with the policy \policy, or is a \policy-transition, iff it is compatible with a rule \prule{\featurecondition}{\featureeffect} in \policy; the latter iff \state satisfies \featurecondition, and the features in \features change across $(\state,\state')$ according to \featureeffect.
A state trajectory $\tau=(\state_0,\state_1,\ldots)$ is compatible with \policy, or it is a \policy-trajectory, iff each $(\state_i,\state_{i+1})$ is a \policy-transition; \policy \defined{solves} task $P$ iff each \emph{maximal} \policy-trajectory seeded at the initial state is finite and ends in a goal state.\footnote{%
  The \policy-trajectory $\state_0,\state_1,\ldots$ is maximal iff it is infinite,
  or it ends in state $\state_n$ that is either a goal or no \policy-transition
  $(\state_n,\state')$ exists.
}
Equivalently, \policy solves $P$ iff \policy is \defined{closed} and \defined{acyclic} in $P$, where the former means there is no maximal \policy-trajectory $\state_0,\ldots,\state_n$ that ends in a non-goal state $\state_n$, and acyclic means there is no infinite \policy-trajectory of non-goal states~\cite{frances-et-al-aaai2021}.
This is a strong solution concept that permits agents to take any \policy-transition $(\state,\state')$ when at \state.
Finally, \policy solves class \problemclass iff it solves each task in \problemclass.

\subsection{Indexical Policies}

Standard rules suffice for many domains but lack expressivity in others, along two axes.
First, the complexity of required features (as measured by the size of their parse tree) can be prohibitively large. 
Second, features that identify the correct transitions at critical states may not exist at all.

Indexical policies \cite{bonet-et-al-icaps2024} increase the expressivity of standard policies by considering a finite set \modes of \defined{(operating) modes} (also called memory states), and a finite set \registers of \defined{registers}.
The modes implement sequencing and contexts that activate/deactivate rules.
Registers provide a focus on specific objects, or object pairs, that the policy uses to define subproblems.
Rules in an indexical policy (i.e., indexical rules) over vocabulary \featurevocabulary are of 3 sorts:
\begin{enumerate}[leftmargin=*, label=$\bullet$]
  \item \defined{transition rules} ``\idxRule{\mode}{\featurecondition}{\featureeffect}{\mode'}''
    where \prule{\featurecondition}{\featureeffect} is a standard rule over \featurevocabulary,
    and $\set{\mode,\mode'}\subseteq\modes$ are modes;
  \item \defined{load rules} ``\loadRule{\mode}{\featurecondition}{\myconcept}{\register}{\mode'}''
    where \featurecondition is a feature condition, $\myconcept\in\featurevocabulary$ is a concept,
    $\register\in\registers$ is a register, and $\set{\mode,\mode'}\subseteq\modes$ are modes; and
  \item \defined{do rules} ``\doRuleEff{\mode}{\featurecondition}{\texttt{op}}{\myconcept_1,\ldots,\myconcept_k}{\featureeffect}{\mode'}'',
    where \prule{\featurecondition}{\featureeffect} is a standard rule over \featurevocabulary,
    \texttt{op} is the label of a $k$-arity action schema, $\set{\myconcept_1,\ldots,\myconcept_k}\subseteq\featurevocabulary$ are concepts,
    and $\set{\mode,\mode'}\subseteq\modes$ are modes.
\end{enumerate}
The semantics for indexical rules must account for the current operating mode and the content of the registers.
An \defined{augmented state} is a tuple $\augmented=(\state,\mode,v)$ where \state is a (goal-extended) planning state, \mode is an operating mode, and $v$ is a register valuation.
For concept registers $\register$, $v[\register]\in\set{\bot}\cup U$, while for role registers, $v[\register]\in\set{\bot}\cup(U\times U)$, where $U$ is the universe for state \state.
We refer to the components of $\augmented$ as \StateX{\augmented}, \Mode{\augmented}, and \Reg{\augmented}.
A transition $(\augmented,\augmented')$ between augmented states is compatible with the rules above as follows:
\begin{enumerate}[leftmargin=*, label=$\bullet$]
  \item ``\idxRule{\mode}{\featurecondition}{\featureeffect}{\mode'}'' iff
    $(\Mode{\augmented},\Mode{\augmented'})=(\mode,\mode')$,
    $\Reg{\augmented}=\Reg{\augmented'}$, and
    $(\StateX{\augmented},\StateX{\augmented'})$ is compatible with \prule{\featurecondition}{\featureeffect};
  \item ``\loadRule{\mode}{\featurecondition}{\myconcept}{\register}{\mode'}'' iff
    $(\Mode{\augmented},\Mode{\augmented'})\,{=}\,(\mode,\mode')$,
    $\StateX{\augmented'}=\StateX{\augmented}$,
    \featurecondition holds in \augmented,
    $\Reg{\augmented'}[\register]$ belongs to the denotation of \myconcept in
    \augmented, and
    $\Reg{\augmented'}[\register']=\Reg{\augmented}[\register']$ for
    $\register'\neq\register$; and
  \item ``\doRuleEff{\mode}{\featurecondition}{\texttt{op}}{\myconcept_1,\ldots,\myconcept_k}{\featureeffect}{\mode'}'' iff
    $\Mode{\augmented}\,{=}\,\mode$, $\Mode{\augmented'}\,{=}\,\mode'$,
    $\Reg{\augmented}=\Reg{\augmented'}$, and there is a ground action $a$
    mapping \StateX{\augmented} to \StateX{\augmented'} such that
    $(\StateX{\augmented},\StateX{\augmented'})$
    is compatible with \prule{\featurecondition}{\featureeffect},
    $\mathrm{label}(a) = \texttt{op}$, and each argument $o_i$ of $a$ belongs
    to the denotation of $\myconcept_i$ in \augmented, for $i=1,\ldots,k$.
\end{enumerate}
For load rules, the denotation of \myconcept may contain multiple objects, yet only one of them is \emph{loaded} into \register.
A slightly different load replaces the concept \myconcept by role \myrole, and the concept register by a role register.
Modules and call rules \cite{bonet-et-al-icaps2024} are left for future work.

An indexical policy is thus a tuple $\policy=\tup{\modes,\registers,\featurevocabulary,\mode_0,\policyrules}$ where \modes and \registers are finite sets of modes and registers, \featurevocabulary is a vocabulary of concepts, roles, and features, $\mode_0$ is the initial mode, and \policyrules is a finite set of indexical rules.
The vocabulary grammar is extended with concepts $\myconcept_\register$ for concept registers \register whose denotation is the singleton that contains the object in \register (or $\emptyset$ if \register is empty); similarly with roles $\myrole_\register$ for role registers \register.

The execution of an indexical policy \policy over a task $P$ generates trajectories $\augmented_0,\augmented_1,\ldots$ of augmented states seeded at $\augmented_0=(\state_0,\mode_0,v_0)$, where $v_0[\register]=\bot$ for each register $\register\in\registers$.

\section{Structural Termination}

Structural termination of a policy \policy means that the policy cannot induce infinite trajectories just because of the way features change, detached from their semantic meaning, under the assumption
that the numerical features evaluate to non-negative bounded integers.
The bounds for the features are not uniform across tasks; they may vary by task.

For example, the policy with the rules \prule{\set{H}}{\set{\neg H}} and \prule{\set{\neg H,\GT{n}}}{\set{H,\DEC{n}}} over (Boolean) $H$ and (numerical) $n$ cannot induce an infinite trajectory: every rule flips $H$, the second decrements $n$ and the first does not change its value.
Eventually, $n$ hits a minimum where no further decrement is available.
This is independent of their semantic interpretation.

Policies that obey structural termination satisfy acyclicity, one of the two conditions for solution.
Termination of a standard policy \policy over the features in \features can be decided by \sieve \cite{srivastava-et-al-aaai2011} in space that is exponential in $|\features|$. 
\inlinecite{bonet:kr2025} give a parametrically tractable criterion, for structural termination of standard policies.

\subsection{\sieve and Rule Elimination}

Let \policy be a standard policy over the features $\features=\features_{\boolsort}\cup\features_{\numsort}$.
A Boolean (feature) \defined{valuation} for a state \state is an assignment $\valuation_{\state}$ in $\valuations=\set{0,1}^\features$ such that $\valuation_{\state}(\booleanfeature)=\bracket{\booleanfeature(\state)=1}$ for Boolean features $\booleanfeature\in\features_{\boolsort}$, and $\valuation_{\state}(\numericalfeature)=\bracket{\GT{\numericalfeature(\state)}}$ for numerical features $\numericalfeature\in\features_{\numsort}$.
Let $(\valuation,\valuation')$ be a pair of valuations.
A set \featurecondition of feature conditions is satisfied by \valuation, written as $\valuation\vDash\featurecondition$, iff:
\begin{enumerate}[leftmargin=*, label=--]
  \item $\booleanfeature\in\featurecondition\implies\valuation(\booleanfeature)=1$, and
        $\neg\booleanfeature\in\featurecondition\implies\valuation(\booleanfeature)=0$; and
  \item $\EQ{\numericalfeature}\in\featurecondition\,{\implies}\,\valuation(\numericalfeature)\,{=}\,0$, and
        $\GT{\numericalfeature}\in\featurecondition\,{\implies}\,\valuation(\numericalfeature)\,{=}\,1$.
\end{enumerate}
Likewise, for a set \featureeffect of feature effects, $(\valuation,\valuation')\vDash\featureeffect$ iff
\begin{enumerate}[leftmargin=*, label=--]
  \item $\booleanfeature\in\featureeffect\implies\valuation'(\booleanfeature)=1$ and
        $\neg\booleanfeature\in\featureeffect\implies\valuation'(\booleanfeature)=0$;
  \item $\set{\booleanfeature,\neg\booleanfeature,\UNK{\booleanfeature}}
        \cap\featureeffect=\emptyset\implies
        \valuation(\booleanfeature)=\valuation'(\booleanfeature)$;
  \item $\DEC{\numericalfeature}\in\featureeffect\,{\implies}\,\valuation(\numericalfeature)\,{=}\,1$ and
        $\INC{\numericalfeature}\in\featureeffect\,{\implies}\,\valuation'(\numericalfeature)\,{=}\,1$; and
  \item $\set{\DEC{\numericalfeature},\INC{\numericalfeature},
        \UNK{\numericalfeature}}\cap\featureeffect=\emptyset\implies
        \valuation(\numericalfeature)=\valuation'(\numericalfeature)$.
\end{enumerate}
Note that an effect of the form \UNK{\feature} imposes no restrictions.

\sieve works over the labeled graph induced by \policy, whose vertices are the Boolean valuations and that has a labeled edge $(\valuation,\policyrule,\valuation')$ iff there is a rule $\policyrule=\prule{\featurecondition}{\featureeffect}$ such that $\valuation\vDash\featurecondition$ and $(\valuation,\valuation')\vDash\featureeffect$.\footnote{%
  \label{foot}
  task-dependent \sieve runs on the graph induced by a task $P$ whose vertices
  correspond to the Boolean valuations of states \emph{reachable} in $P$, and with edges
  $(\valuation_{\state},\policyrule,\valuation_{\state'})$ whenever the state transition
  $(\state,\state')$ is compatible with the policy rule \policyrule.
}
In such a case, we write $(\featurecondition,\featureeffect) \vdash (\valuation,\policyrule,\valuation')$.
\sieve removes edges from the graph iteratively until either it becomes acyclic, in which case \sieve accepts, or no more edges can be removed, in which case \sieve rejects.
A labeled edge $(\valuation,\policyrule,\valuation')$, for $\policyrule=\prule{\featurecondition}{\featureeffect}$, within a strongly connected component (SCC) can be removed iff either $E$ contains \DEC{\numericalfeature} (resp.\ \INC{\numericalfeature}) for some numerical feature \numericalfeature and no edge in the SCC contains \INC{\numericalfeature} (resp.\ \DEC{\numericalfeature}) or \UNK{\numericalfeature}; or \policyrule may flip the value of a Boolean feature \booleanfeature, and no other rule in the SCC may flip the value in the opposite direction.
The SCCs are recomputed whenever an edge is removed.
The following is known \cite{srivastava-et-al-aaai2011,bonet-geffner-jair2024}:

\begin{theorem}
  \label{theorem:1}
  If task-dependent \sieve (see Footnote~\ref{foot}) accepts policy \policy for task $P$, there is no infinite trajectory on $P$ that is compatible with \policy.
  If task-agnostic \sieve accepts \policy, no infinite trajectory on any task $P$ is compatible with \policy.
\end{theorem}

\sieve constructs the policy graph and thus requires space that is exponential in $|\features|$, the number of features.
If \sieve does not accept a graph, it means that the graph contains an infinite trajectory $u_0,u_1,\ldots$ in which there is either a Boolean feature that may flip infinitely often, or there is a numerical feature that is increased \emph{and} decreased infinitely often.
Since not every such trajectory is necessarily realized in a planning problem with a finite number of objects, \sieve is incomplete when restricted to such problems.

A more efficient termination test is rule elimination \cite{drexler-et-al-jair2024}.
For policy \policy with rule set \policyrules, rules are removed, features are marked, until the fixpoint:
\begin{enumerate}[leftmargin=*, label=(R\arabic*)]
  \item remove a rule with an unopposed numerical progress witness and mark that feature;
  \item remove a rule with an unopposed Boolean progress witness and mark that feature; or
  \item remove a rule with a progress witness when every opponent's condition is complementary to the candidate's condition on an already marked feature; add no mark.
\end{enumerate}
A numerical progress witness is a decrease (resp.\ increase); its opponents are other rules that potentially increase (resp.\ decrease) the same feature.
A Boolean progress witness is a rule whose condition requires one value and whose effect sets the other; its opponents potentially set the feature back.
Two conditions are \defined{complementary} on a feature when they require opposite abstract values.

\begin{theorem}[\inlinecite{drexler-et-al-jair2024}]
  \label{theorem:2}
  If all rules in the policy \policy are removed by steps R1--R3, for any task $P$, there is no infinite trajectory compatible with \policy.
  The fixed point computation runs in polynomial time and the number of R1--R3 steps is linear in the number of rules in \policy.
\end{theorem}

\section{Termination of Indexical Policies}
\label{sec:verifying-indexical-policies}

\nosectionappendix
\begin{toappendix}
  \apxsection{Supplements for Section: Termination of Indexical Policies}
\end{toappendix}

The tests implemented by \sieve (exponential) and rule elimination (polynomial) target standard policies.
In this section, we adapt these tests for indexical policies.

\subsection{Mode-Aware Abstraction and \sieve}

We consider policy graphs with vertices $(\mode,\valuation)$, where \mode is an operating mode and \valuation a Boolean valuation; register contents are ignored, as a task-agnostic test cannot account for them.

Formally, the graph \mypolicygraph{\policy} for an indexical policy $\policy=\tup{\modes,\registers,\featurevocabulary,\mode_0,\policyrules}$ has vertices for each pair in $\modes\times\valuations$.
To define the edges, let us first consider tuples $(\mode_\policyrule,\featurecondition_\policyrule,\featureeffect_\policyrule,\mode'_\policyrule)$ associated to indexical rules \policyrule, independent of valuations \valuation:
\begin{enumerate}[leftmargin=*, label=$\bullet$]
  \item transition rules ``\idxRule{\mode}{\featurecondition}{\featureeffect}{\mode'}'':
    $(\mode_\policyrule,\featurecondition_\policyrule,\featureeffect_\policyrule,\mode'_\policyrule)$
    $=(\mode,\featurecondition,\featureeffect,\mode')$;
  \item load rules ``\loadRule{\mode}{\featurecondition}{\myconcept}{\register}{\mode'}'':
    $(\mode_\policyrule,\featurecondition_\policyrule,\featureeffect_\policyrule,\mode'_\policyrule)$
    $\,{=}\,(\mode,\featurecondition,\featureeffect,\mode')$
    where $\featureeffect=\set{\UNK\phi \mid \phi\in\Psi(\register)}$; and
  \item do rules ``\doRuleEff{\mode}{\featurecondition}{\texttt{op}}{\myconcept_1,\ldots,\myconcept_k}{\featureeffect}{\mode'}'':
    $(\mode_\policyrule,\featurecondition_\policyrule,\featureeffect_\policyrule,\mode'_\policyrule)$
    $=(\mode,\featurecondition,\featureeffect,\mode')$.
\end{enumerate}
Here $\Psi(\register)$ is the set of Boolean and numerical features in $\featurevocabulary(\register)$, the \emph{least} subset of the vocabulary that contains $\myconcept_\register$ ($\myrole_\register$ for a role register) and every concept, role, or feature, including distance features, whose definition refers to an element of $\featurevocabulary(\register)$; a fixed point over the vocabulary computes it.

With the tuples $(\mode,\featurecondition_\policyrule,\featureeffect_\policyrule,\mode')$ computed, we define the edges of the graph \mypolicygraph{\policy}:
$((\mode,\valuation),\ell,(\mode',\valuation'))$ is an edge iff there is a tuple $(\mode_\policyrule,\featurecondition_\policyrule,\featureeffect_\policyrule,\mode'_\policyrule)$ such that $(\mode,\mode')=(\mode_\policyrule,\mode'_\policyrule)$ and $(\featurecondition_\policyrule,\featureeffect_\policyrule)\vdash(\valuation,\ell,\valuation')$.

\begin{toappendix}
  \begin{apxlemma}[Projection fact]
    \label{lemma:projection}
    If \tup{\augmented_0,\augmented_1,\ldots} is a \policy‑trajectory on task $P$,
    then the sequence of pairs \tup{(\mode_0,\nu_0), (\mode_1, \nu_1), \ldots},
    where $\mode_i=\Mode{(\augmented_i)}$ and $\nu_i$ is the Boolean feature
    valuation for state $\StateX{(\augmented_i)}$, is a walk in
    \mypolicygraph{\policy}.
  \end{apxlemma}
  \begin{proof}
    This is what licenses passing from ``infinite trajectory of augmented states''
    to ``infinite walk in the finite graph \mypolicygraph{\policy}'' in the proof. It
    holds rule‑type by rule‑type:
    \begin{enumerate}[leftmargin=*, label=\arabic*.]
      \item For a transition rule ``\idxRule{\mode}{\featurecondition}{\featureeffect}{\mode'}'',
        compatibility of $(\augmented_i, \augmented_{i+1})$ with the rule directly gives
        $(\featurecondition_\policyrule, \featureeffect_\policyrule) \vDash (\nu_i, \policyrule, \nu_{i+1})$
        with $(\mode,\mode')$ the corresponding mode pair, by definition of \mypolicygraph{\policy}'s edges.
      \item For a do rule, identical, since the semantics again require $(\StateX{\augmented}, \StateX{\augmented'})$
        compatible with \prule{\featurecondition}{\featureeffect}.
      \item For a load rule ``\loadRule{\mode}{\featurecondition}{\myconcept}{\register}{\mode'}'',
        the state does not change (i.e., $\StateX({\augmented}) = \StateX{\augmented'}$) and
        the associated standard rule has effect
        $\featureeffect_{\policyrule} = \set{ \UNK{\psi} \mid | \psi\in\features(\policyrules)}$,
        which is vacuous.
    \end{enumerate}

    Hence $(\nu_i, \nu_{i+1})$ trivially satisfies $\featureeffect_\policyrule$,
    regardless of which object is loaded into \register -- this is exactly why
    load rules mark every register‑dependent feature with ``?'' rather than
    omitting it: omission would assert unchanged, which need not hold once the
    register content changes, while ``?'' asserts nothing.
    This is the step that lets the proof discard register content and still
    get a legitimate edge of \mypolicygraph{\policy}.
  \end{proof}

  \begin{apxlemma}[Rule persistence]
    \label{lemma:persistence}
    If rule \policyrule is removed from a standard rule set \policyrules
    by one application of step R1, R2, or R3 (with any inherited feature
    markings $Z$), then on every task $P$, \policyrule occurs at most
    finitely many times along any \policyrules‑trajectory.
  \end{apxlemma}
  \begin{proof}[Proof sketch.]
    An R1‑removal means \policyrule has an unopposed numerical progress
    witness \DEC{\numericalfeature} (the \INC{\numericalfeature} case is symmetric):
    no rule anywhere in \policyrules contains \INC{\numericalfeature}.
    Since no rule increases $\numericalfeature$, $\numericalfeature$ is
    non‑increasing along any \policyrules‑trajectory; since \numericalfeature
    is bounded below, it can strictly decrease only finitely often, and
    \policyrule's firing requires a strict decrease, so \policyrules finitely often.
    An R2‑removal is analogous: \policyrule's condition requires \booleanfeature
    atone value and its effect sets the other; since no rule in \policyrules sets
    \booleanfeature back, once flipped, $b$ cannot satisfy \policyrule's precondition
    again, so \policyrule fires at most once more after any point where \booleanfeature
    has already been flipped by \policyrule.
    An R3‑removal relies on features already marked (hence, by induction,
    already eventually‑constant along any trajectory by the R1/R2 argument);
    once such a feature stabilizes, \policyrule's opponents' preconditions
    (complementary to \policyrule's on that feature) become permanently
    unsatisfiable or \policyrule's own applicability collapses accordingly,
    giving the same conclusion by induction on removal order.
  \end{proof}

  \begin{apxlemma}[Confinement fact]
    \label{lemma:confiment}
    In a finite directed graph, any infinite walk has a suffix that stays entirely
    within a single strongly connected component, namely the SCC containing the set
    of nodes visited infinitely often.
  \end{apxlemma}
  \begin{proof}
    Straightforward.
  \end{proof}
\end{toappendix}

\begin{theoremrep}[\sieve for indexical policies]
  \label{thm:sieve:indexical}
  Let \policy be an indexical policy.
  If \sieve accepts \mypolicygraph{\policy}, for any task $P$, there is no infinite trajectory in $P$
  that is compatible with \policy.
\end{theoremrep}
\begin{proof}
  For a proof by contradiction, let us suppose that \sieve accepts \mypolicygraph{\policy},
  and there is a task $P$ and infinite \policy-trajectory of augmented states $\augmented_0,\augmented_1,\ldots$ in $P$.
  Let $S$ be the set of recurrent (augmented) states in the trajectory, which is finite
  since $P$ has a finite number of objects, and let $R$ be the set of recurrent rules
  that are responsible for the transition within $S$.
  Since the numerical features are bounded and integer-valued, for each Boolean feature $p$,
  it value is constant across all recurrent states or it flips value infinitely often.
  Likewise, for each numerical feature $n$, its value remains constant in $S$, or it
  is increased and decreased infinitely often.
  On the other hand, the Boolean valuation of the recurrent states belong to the same SCC.
  Therefore, such an SCC cannot be ``eliminated'' by \sieve as for this to occur,
  there cannot be a Boolean that changes value, and there must be at least one
  numerical feature that is either increased and not decreased, or vice versa.
  This contradicts the supposition that \sieve accepts \mypolicygraph{\policy}.
\end{proof}

\subsection{Mode-Aware Rule Elimination}

\newcommand{\std}{\ensuremath{\mathrm{std}}}
\newcommand{\policyrulesstd}{\ensuremath{\policyrules_{\std}}\xspace}

Rule elimination can be directly applied to the set
$\policyrulesstd=\set{\prule{\featurecondition_\policyrule}{\featureeffect_\policyrule} \mid \policyrule\in\policyrules}$
of standard policy rules induced by \policy: %

\begin{theoremrep}[Naive rule elimination for indexical policies]
  \label{thm:naive}
  Let $\policy=\tup{\modes,\registers,\featurevocabulary,\mode_0,\policyrules}$ be an indexical policy.
  If rule elimination applied to
  $\policyrulesstd=\set{\prule{\featurecondition_\policyrule}{\featureeffect_\policyrule} \mid \policyrule\in\policyrules}$
  removes all rules, \policy cannot yield infinite trajectories on any task $P$.
\end{theoremrep}
\begin{proof}
  By contradiction. Suppose rule elimination empties \policyrulesstd, yet \policy
  it yields an infinite trajectory \tup{\augmented_0, \augmented_1, \ldots}
  on some task $P$.
  By Lemma~\ref{lemma:projection} applied at the level of standard rules:
  for each index $i$, the transition $(\augmented_i,\augmented_{i+1})$ is compatible with
  some indexical rule $\policyrule_i \in \policyrules$, and by the case analysis in
  the proof of Lemma~\ref{lemma:projection}, $(s_i, s_{i+1})$ is compatible with the
  derived standard rule $\prule{\featurecondition_{r_i}}{\featureeffect_{\policyrule_i}} \in \policyrulesstd$,
  where $s_i = \StateX{(\augmented_i)}$.
  Hence \tup{s_0, s_1, \ldots} is an infinite trajectory on $P$
  compatible with the standard policy \policyrulesstd.
  But by hypothesis rule elimination removes every rule of \policyrulesstd,
  so by Theorem~\ref{theorem:2}, for every task there is no infinite trajectory
  compatible with \policyrulesstd.
  Contradiction, and thus there is no such infinite \policy-trajectory exists,
  on any task $P$.
\end{proof}

The following policy for Ferry was learned in our experiments (modes and features renamed):

\newcommand{\mselect}{\ensuremath{\mode_{\mathit{select}}}\xspace}
\newcommand{\mapproach}{\ensuremath{\mode_{\mathit{approach}}}\xspace}
\newcommand{\mboard}{\ensuremath{\mode_{\mathit{board}}}\xspace}
\newcommand{\mcross}{\ensuremath{\mode_{\mathit{cross}}}\xspace}
\newcommand{\munload}{\ensuremath{\mode_{\mathit{unload}}}\xspace}
\newcommand{\cund}{\ensuremath{\myconcept_{u}}\xspace}
\newcommand{\csel}{\ensuremath{\myconcept_{s}}\xspace}
\newcommand{\cloc}{\ensuremath{\myconcept_{\ell}}\xspace}
\newcommand{\ctgt}{\ensuremath{\myconcept_{g}}\xspace}
\newcommand{\cfer}{\ensuremath{\myconcept_{f}}\xspace}
\newcommand{\atcar}{\ensuremath{b_{\ell}}\xspace}
\newcommand{\attgt}{\ensuremath{b_{g}}\xspace}

\noindent%
\begin{minipage}{\linewidth}\small
\begin{alignat*}{2}
  &1.\; &&\loadRule{\mselect}{\emptyset}{\cund}{\register}{\mapproach} \,, \\
  &2.\; &&\loadRule{\mapproach}{\set{\atcar}}{\csel}{\register}{\mboard} \,, \\
  &3.\; &&\doRuleEff{\mapproach}{\set{\neg\atcar}}{\texttt{sail}}{\cfer,\cloc}{\set{\atcar,\UNK\attgt}}{\mboard} \,, \\
  &4.\; &&\doRuleEff{\mboard}{\emptyset}{\texttt{board}}{\csel,\cloc}{\set{\neg\atcar,\UNK\attgt}}{\mcross} \,, \\
  &5.\; &&\loadRule{\mcross}{\set{\attgt}}{\csel}{\register}{\munload} \,, \\
  &6.\; &&\doRuleEff{\mcross}{\set{\neg\attgt}}{\texttt{sail}}{\cfer,\ctgt}{\set{\attgt,\UNK\atcar}}{\munload} \,, \\
  &7.\; &&\doRuleEff{\munload}{\emptyset}{\texttt{debark}}{\csel,\ctgt}{\set{\DEC{n},\UNK\atcar,\UNK\attgt}}{\mselect} \,.
\end{alignat*}
\end{minipage}

\smallskip
\noindent \policy has features $\features_{\numsort}=\set{n}$ and $\features_{\boolsort}=\set{\atcar,\attgt}$, modes $\modes=\{\mselect,$ $\mapproach,$ $\mboard,$ $\mcross,\munload\}$, and the register \register.
The concept \cund denotes the undelivered cars, \csel the car in \register, \cloc and \ctgt its current and goal locations, and \cfer the location of the ferry; $n$ counts the undelivered cars.
The Boolean feature \atcar (\attgt) captures whether the ferry is at location \cloc (\ctgt).
If the ferry is already at \cloc (\ctgt), rule~2 (5) only reloads the same car to change the mode.
Both Boolean features depend on the register, and thus the load rules have implied effects $E=\set{\UNK\atcar,\UNK\attgt}$.
Rule elimination removes rule~7, which decreases $n$ and has no opponents.
The remaining six rules are a non-empty fixed point for rule elimination: every rule that achieves \atcar or \attgt has an opponent with effect \UNK\atcar or \UNK\attgt, respectively.
Thus structural termination cannot be established, although $n$ keeps decreasing.

Let us define the mode graph $\mypolicygraph{\modes}(\policyrules')$ for a subset $\policyrules'$ of indexical rules.
The vertices of the graph only correspond to modes, and there is a (labeled) edge $(\mode,\policyrule,\mode')$ iff the indexical rule \policyrule
has a mode transition $\mode\to\mode'$.
Let $K$ be an SCC of $\mypolicygraph{\modes}(\policyrules')$, and let $\policyrules'[K]=\set{\policyrule\in\policyrules \mid (\mode,\policyrule,\mode')\in K}$ be the set of rules that label the edges within $K$.
Clearly, $\policyrules'[K]$ and $\policyrules'[K']$ are disjoint for different SCCs $K$ and $K'$.
The following recursive elimination algorithm operates on sets \modes, \policyrules and $Z$ for modes, rules, and marked features, resp.:

\begin{simplebox}
  \begin{algorithmic}[1]
    \Function{RuleElimination}{$\modes,\policyrules,Z$}
      \State $(\policyrules',Z')\gets\textsc{StandardRuleElimination}(\policyrules,Z)$
      \State \algorithmicif\ $\policyrules'=\emptyset$ \algorithmicthen\ \textbf{accept}
      \State $\mathcal S\gets\textsc{GetSCCs}(\mypolicygraph{\modes}(\policyrules'))$
      \State \algorithmicif\ $\mathcal S=\{\modes\}$ \algorithmicthen\ \textbf{reject} \Comment{\scriptsize No further decomposition}
      \For{$\component\in\mathcal S$}
        \State $v_{\component}\gets\textsc{RuleElimination}(\component,\policyrules'[\component],Z\,{\cup}\,Z')$
        \State \algorithmicif\ $v_{\component}=\textbf{reject}$ \algorithmicthen\ \textbf{reject}
      \EndFor
      \State \textbf{accept}
    \EndFunction
  \end{algorithmic}
\end{simplebox}
\textsc{StandardRuleElimination} refers to the rule elimination algorithm for standard rules, not indexical rules.
The initial call is $\textsc{RuleElimination}(\modes,\policyrules,\emptyset)$.
The algorithm first runs standard rule elimination with the feature markings $Z$ inherited from ancestor calls. It obtains residual rules $\policyrules'$ and new feature markings $Z'$, accepting if $\policyrules'=\emptyset$.
Else, it decomposes $\mypolicygraph{\modes}(\policyrules')$ into the set of SCCs $\mathcal S$.
If $\mathcal S=\set{\modes}$, the call rejects because neither elimination nor decomposition made further progress. 
Otherwise, it recurses on $\policyrules'[\component]$ with markings $Z\cup Z'$ for every component $\component\in\mathcal S$, and accepts iff all recursive calls accept.
Markings are inherited along each recursion branch but are not shared between sibling calls.

\begin{theoremrep}[Rule elimination for indexical policies]
  \label{thm:rule-elimination:indexical}
  If \textsc{RuleElimination} accepts the rule set \policyrules in the indexical
  policy $\policy=\tup{\modes,\registers,\featurevocabulary,\mode_0,\policyrules}$,
  $\policy$ cannot generate infinite trajectories on any task $P$.
\end{theoremrep}
\begin{proof}
  By contradiction. Suppose the call accepts, yet there is a task $P$ with an
  infinite \policy‑trajectory \tup{\augmented_0, \augmented_1, \ldots}.

  We track the recursive computation of \textsc{RuleElimination} along a branch
  that must, by construction, ``follow'' this trajectory, and derive a contradiction
  at the point where that branch terminates.
  Concretely, we build a strictly decreasing chain of triples
  $(\modes_0,\policyrules_0, i_0) = (\modes, \policyrules, \emptyset)$,
  $(\modes_1,\policyrules_1, i_1)$, \ldots with $\modes = \modes_0 \supsetneq\modes_1\supsetneq\cdots$
  and
  with the property that the trajectory suffix from index $i_k$ onward is an infinite
  \policy‑trajectory whose mode components stay in $\modes_k$ and whose transitions
  are all justified by rules in $\policyrules_k$, and such that
  $\textsc{RuleElimination}(\modes_k, \policyrules_k, Z_k)$ is a
  node on the accepting computation branch.

  Constructing step $k\to k+1$, given the call $\textsc{RuleElimination}(\modes_k, \policyrules_k, Z_k)$
  is on the accepting branch, with the trajectory suffix as described:
  \begin{enumerate}[leftmargin=*, label=\arabic*.]
    \item Compute $(\policyrules'_k, Z'_k) = \textsc{StandardRuleElimination}(\policyrules_k, Z_k)$.
      By Lemma~\ref{lemma:persistence}, every rule removed at this step occurs only finitely often
      in the trajectory suffix, so there is an index $i' \geq i_k$ from which on every transition
      is justified by a rule in $\policyrules'_k$.
      \begin{enumerate}[leftmargin=*, label=$\bullet$]
        \item If $\policyrules'_k = \emptyset$: then (by the same projection argument as in
          Theorem~\ref{thm:naive}'s proof, now restricted to the suffix from $i'$) the planning‑state projection
          from index $i'$ onward is an infinite trajectory compatible with the standard policy
          \set{ \prule{\featurecondition_\policyrule}{\featureeffect_\policyrule} \mid \policyrule\in\policyrules_k },
          while \textsc{StandardRuleElimination} empties this very set.
          By Theorem~\ref{theorem:2} this is impossible.
          \textbf{Contradiction: the chain stops here.}
        \item Otherwise $\policyrules'_k \neq \emptyset$, and since the call accepts,
          it must accept via the decomposition branch, i.e. $\mathcal{S} = \textsc{GetSCCs}(\mypolicygraph{\modes}(\policyrules'_k)) \neq \set{ \modes_k }$
          (line 5 does not reject) and $\textsc{RuleElimination}(K, \policyrules'_k[K], Z_k \cup Z'_k)$ accepts for every $K \in \mathcal{S}$.
      \end{enumerate}
    \item By the Confinement fact applied to the mode‑component sequence of the trajectory suffix from index $i'$
      (an infinite walk in the finite graph $\mypolicygraph{\modes}(\policyrules'_k)$, since every transition from
      $i'$ on is justified by a rule in $\policyrules'_k$ and hence traverses an edge of $\mypolicygraph{\modes}(\policyrules'_k)$):
      there is an SCC $M_k \in \mathcal{S}$ and an index $i_{k+1} \geq i'$ such that the mode component stays
      in $\modes_{k+1}$ forever from $i_{k+1}$ on.
      Since transitions after $i_{k+1}$ never leave $\modes_{k+1}$, each such transition's rule has both
      its mode endpoints in $\modes_{k+1}$, i.e. is a rule of $\policyrules'_k[\modes_{k+1}] =: \policyrules_{k+1}$.
      Set $Z_{k+1} = Z_k \cup Z'_k$.
      Since $\mathcal{S} \neq \set{\modes_k}$, every $K \in \mathcal{S}$ -- in particular $\modes_{k+1}$ --
      satisfies $\modes_{k+1} \subsetneq \modes_k$ (an SCC decomposition with more than one ``outcome node''
      only equals the whole vertex set when there is exactly one SCC, which is precisely the excluded case).
      So the chain strictly decreases: $\modes_k \supsetneq \modes_{k+1}$.
      By construction, $\textsc{RuleElimination}(\modes_{k+1}, \policyrules_{k+1}, Z_{k+1})$
      is one of the accepting recursive calls, and the trajectory suffix from $i_{k+1}$
      witnesses the required properties for the next round.
  \end{enumerate}

  Because \modes is finite, the strictly decreasing chain $\modes_0 \supsetneq \modes_1 \supsetneq \cdots$
  cannot continue indefinitely through case 2 alone; some step must instead terminate via case 1 ($\policyrules'_k = \emptyset$),
  since that is the only other way a node on the branch can be resolved (rejection is excluded because we are on an accepting
  run, and looping forever in case 2 is excluded by finiteness of \modes).
  But case 1 was shown to yield an immediate contradiction.
  Hence the initial assumption is false: \policy has no infinite trajectory on any task $P$.
\end{proof}

This time, the policy for Ferry is certified as terminating: after rule elimination removes rule~7 ($\munload\to\mselect$), the mode graph is acyclic and decomposes into singleton components $\component$ with $\policyrules'[\component]=\emptyset$.

Rule elimination for indexical policies is less powerful than \sieve but more efficient; it runs in polynomial time with a linear number of elimination steps. 
A \defined{hybrid algorithm} that mixes rule elimination and \sieve obtains the same expressiveness as \sieve at a potentially reduced cost.
The modification is minimal: in line~5, run \sieve on \policyrules, rather than direct rejection, and accept/reject according to \sieve.

\begin{toappendix}
  \begin{apxlemma}[SCC decomposition of Sieve]
    \label{lemma:decomposition}
    Let \policyrules be a set of indexical rules with mode graph $\mypolicygraph{\modes}(\policyrules)$
    decomposing into SCCs $K_1, \ldots, K_p$. For each $K-j$, let $\features_j \subseteq \features$ be
    the set of features tested or changed by some rule in $\policyrules[K_j]$ (as in the complexity
    discussion after Theorem~\ref{thm:hybrid} in the main text), and let \mypolicygraph{\policy[K_j]}
    be the graph with vertices $K_j \times \set{0,1}^{\features_j}$ and edges induced by
    $\policyrules[K_j]$ exactly as \mypolicygraph{\policy} is induced by \policyrules.
    Then, \sieve accepts \mypolicygraph{\policy} iff \sieve accepts \mypolicygraph{\policy[K_j]}
    for every $j = 1, \ldots, p$.
  \end{apxlemma}
  \begin{proof}
    ($\Rightarrow$, contrapositive form used below)
    Every edge of \mypolicygraph{\policy} between vertices $(\mode,\nu)$
    and $(\mode',\nu')$ projects, by definition, to a mode edge $\mode\to\mode'$
    of $\mypolicygraph{\modes}(\policyrules)$.
    Consequently, any cycle of \mypolicygraph{\policy} projects to a closed
    walk of $\mypolicygraph{\modes}(\policyrules)$, which being strongly
    connected lies entirely within one SCC $K_j$; equivalently, two vertices
    $(\mode,\nu)$ and $(\mode',\nu')$ of \mypolicygraph{\policy} lying on a
    common cycle must have $\mode,\mode'$ in the same $K_j$.
    Hence every SCC of \mypolicygraph{\policy} is contained in $K_j\times\set{0,1}^{\features}$
    for a single $j$, so \sieve's iterative edge removal on \mypolicygraph{\policy} decomposes,
    without interaction, into independent removal processes on the $p$ vertex‑blocks
    $K_j\times\set{0,1}^\features$ using only edges from $\policyrules[K_j]$.
    So \sieve accepts \mypolicygraph{\policy} iff it accepts each such block‑restricted
    (but still full‑feature) graph.

    It remains to replace each full‑feature block by its $\feature_j$‑projection
    without changing the verdict.
    Fix $j$ and a feature $\phi\notin\features_j$.
    By definition of $\features_j$, no rule in $\policyrules[K_j]$ tests
    or changes $\phi$; by the effect semantics (an omitted feature is held unchanged),
    $\phi$'s abstract value is constant along every edge of this block.
    Thus the block‑restricted graph is, up to relabeling, a disjoint union of
    $2^{|\features\setminus\features_j|}$ isomorphic copies of \mypolicygraph{\policy[K_j]},
    one for each fixed value of the irrelevant coordinates, since fixing those coordinates
    never gates a condition (they are never tested) and never needs to be verified as an effect
    (they are never in any rule's condition set, and any rule mentioning them is by definition
    already in $\features_j$).
    \sieve's removability criterion depends only on local edge/SCC structure, so it accepts
    each copy iff it accepts \mypolicygraph{\policy[K_j]}, and hence accepts the full block
    iff it accepts \mypolicygraph{\policy[K_j]}.
    Combining with the block decomposition above gives the claim.
  \end{proof}

  \begin{apxlemma}[Domination]
    \label{lemma:domination}
    Let $\policyrules$ be a set of rules, let $Z$ be a set of
    feature markings, and let $\policyrules^\star\subseteq\policyrules$ be the
    fixpoint of steps R1--R3 applied to $(\policyrules,Z)$.
    Suppose that
    \begin{itemize}
      \item[(I)] no rule in $\policyrules$ reverts a marked feature, i.e.,
      no rule potentially increases a feature marked by a decrease, or
      potentially sets back a Boolean feature marked by a change of value.
    \end{itemize}
    Then \sieve accepts the graph induced by $\policyrules$ iff \sieve accepts
    the graph induced by $\policyrules^\star$.
  \end{apxlemma}
  \begin{proof}
    Invariant (I) holds for every marking used during elimination: R1 and R2
    mark a feature only if its progress witness is unopposed, so no remaining
    rule reverts it, and (I) is closed under subsets, so markings inherited by
    a recursive call on $\policyrules'[\component]\subseteq\policyrules'$ satisfy it as well.

    (a) \emph{The verdict of \sieve is independent of the order of edge removals.}
    Deleting edges only splits SCCs and removes opponents.
    Hence an edge that is removable in some graph stays removable after any
    other removal, and every maximal removal sequence deletes the same edges.

    (b) \emph{\sieve can remove all edges induced by $\policyrules\setminus\policyrules^\star$ first.}
    Let $\policyrule_1,\ldots,\policyrule_m$ be the rules of
    $\policyrules\setminus\policyrules^\star$ in the order in which R1--R3 remove them,
    let $\policyrules_i=\policyrules\setminus\set{\policyrule_1,\ldots,\policyrule_{i-1}}$
    be the rules left before step $i$, and assume by induction that \sieve has
    deleted the edges induced by $\policyrule_1,\ldots,\policyrule_{i-1}$.
    Every SCC of the current graph then contains only edges induced by rules in $\policyrules_i$.
    If $\policyrule_i$ is removed by R1 or R2, its progress witness has no opponent
    in $\policyrules_i$, hence none in any SCC, and \sieve removes the edges
    induced by $\policyrule_i$.
    If $\policyrule_i$ is removed by R3 on a marked feature $g$, every opponent's
    condition is complementary to the condition of $\policyrule_i$ on $g$.
    By (I), the abstract value of $g$ changes in one direction only, so no SCC
    contains vertices with both values of $g$.
    The edges induced by $\policyrule_i$ and those of its opponents thus lie in
    different SCCs, the witness is unopposed in its SCC, and \sieve removes
    the edges induced by $\policyrule_i$.

    After these deletions, the remaining graph is the graph induced by
    $\policyrules^\star$. By (a), running \sieve from here yields the same
    verdict as running it on the graph induced by $\policyrules$.
  \end{proof}
\end{toappendix}

\begin{theoremrep}[Hybrid verification]
  \label{thm:hybrid}
  Let $\policy=\tup{\modes,\registers,\featurevocabulary,\mode_0,\policyrules}$ be an indexical policy.
  Hybrid verification accepts \policy iff \sieve accepts it.
  Consequently, if \policy is accepted, it cannot generate infinite trajectories on any task $P$.
\end{theoremrep}
\begin{proof}
  Hybrid verification runs the same recursive procedure as \textsc{RuleElimination},
  except that at a node where $\mathcal{S} = \textsc{GetSCCs}(\mypolicygraph{\modes}(\policyrules')) = \set{\modes_{level}}$
  (the point at which \textsc{RuleElimination} would reject), it instead runs complete
  \sieve on the current local graph and accepts/rejects accordingly.
  We show, by induction on recursion depth exactly as in the proof of Theorem~\ref{thm:rule-elimination:indexical},
  that at every node of the recursion, \textsc{Hybrid} accepts iff \sieve accepts
  the local graph at that node -- taking this at the root gives the theorem, since
  the root's local graph is \mypolicygraph{\policy} itself.

  \noindent\emph{Base case (deepest nodes).}
  A node is a leaf of the recursion either because (a) \textsc{StandardRuleElimination}
  empties the rule set, in which case \textsc{Hybrid} accepts immediately and the local
  graph has no edges, so \sieve trivially accepts it too; or
  (b) $\mathcal{S} = \set{\modes_{level}}$, in which case \textsc{Hybrid} explicitly runs
  \sieve on the local graph and accepts iff \sieve does: agreement holds by construction.

  \noindent\emph{Inductive step.}
  Suppose the node's call is $\textsc{RuleElimination}(\modes_{level}, \policyrules_{level}, Z_{level})$,
  with standard‑elimination residual $\policyrules'\neq\emptyset$ and
  $\mathcal{S} = \textsc{GetSCCs}(\mypolicygraph{\modes}(\policyrules')) \neq \set{\modes_{level}}$,
  so \textsc{Hybrid} recurses into each $K\in\mathcal{S}$ and accepts iff every child accepts.
  By the induction hypothesis, each child's \textsc{Hybrid} verdict agrees with \sieve's
  verdict on that child's local graph \mypolicygraph{\policy[K]} (over features $\features_K$).
  By Lemma~\ref{lemma:decomposition}, \sieve accepts the graph induced by $\policyrules'$ (over
  $\modes_{level}$, full features) iff it accepts \mypolicygraph{\policy[K]} for every $K\in\mathcal{S}$.
  By Lemma~\ref{lemma:domination}, \sieve accepts the graph induced by $\policyrules_{level}$
  (the node's original local graph, before standard elimination) iff it accepts the
  graph induced by the residual $\policyrules'$. Chaining these two equivalences:
  \sieve accepts the local graph at this node iff (Lemma~\ref{lemma:domination}) \sieve accepts the graph induced
  by $\policyrules'$ iff (Lemma~\ref{lemma:decomposition}) \sieve accepts \mypolicygraph{\policy[K]}
  for every $K\in\mathcal{S}$ iff (induction hypothesis) \textsc{Hybrid} accepts
  at every child $K\in\mathcal{S}$ iff \textsc{Hybrid} accepts at this node.

  This completes the induction. Taking the node to be the root, and noting
  the root's local graph is \mypolicygraph{\policy}, we get:
  \textsc{Hybrid} verification accepts $\policy$ iff \sieve accepts \mypolicygraph{\policy}.
\end{proof}

The complexity of hybrid verification compared to \sieve is as follows.
Each call to \sieve is over a subgraph $\G_i$ of \mypolicygraph{\policy} induced by a subset of rules.
Let $\modes_i$ be the subset of modes mentioned in the rules in $\G_i$, and let $\features_i$ be the subset of features changed or tested by some rule in $\G_i$.
Graph $\G_i$ has $|\modes_i|2^{|\features_i|}$ vertices, and \sieve takes time polynomial in its size.
The local modes and rule sets are disjoint, and their total vertex count is $\sum_{i=1}^{N}|\modes_i|2^{|\features_i|}\leq |\modes|2^{f_{\max}}$, where $f_{\max}$ bounds the number of features in the local graphs. 
Full \sieve instead has $|\modes|2^{|\features|}$ vertices.
For Ferry, $N=0$ because rule elimination alone certifies termination.

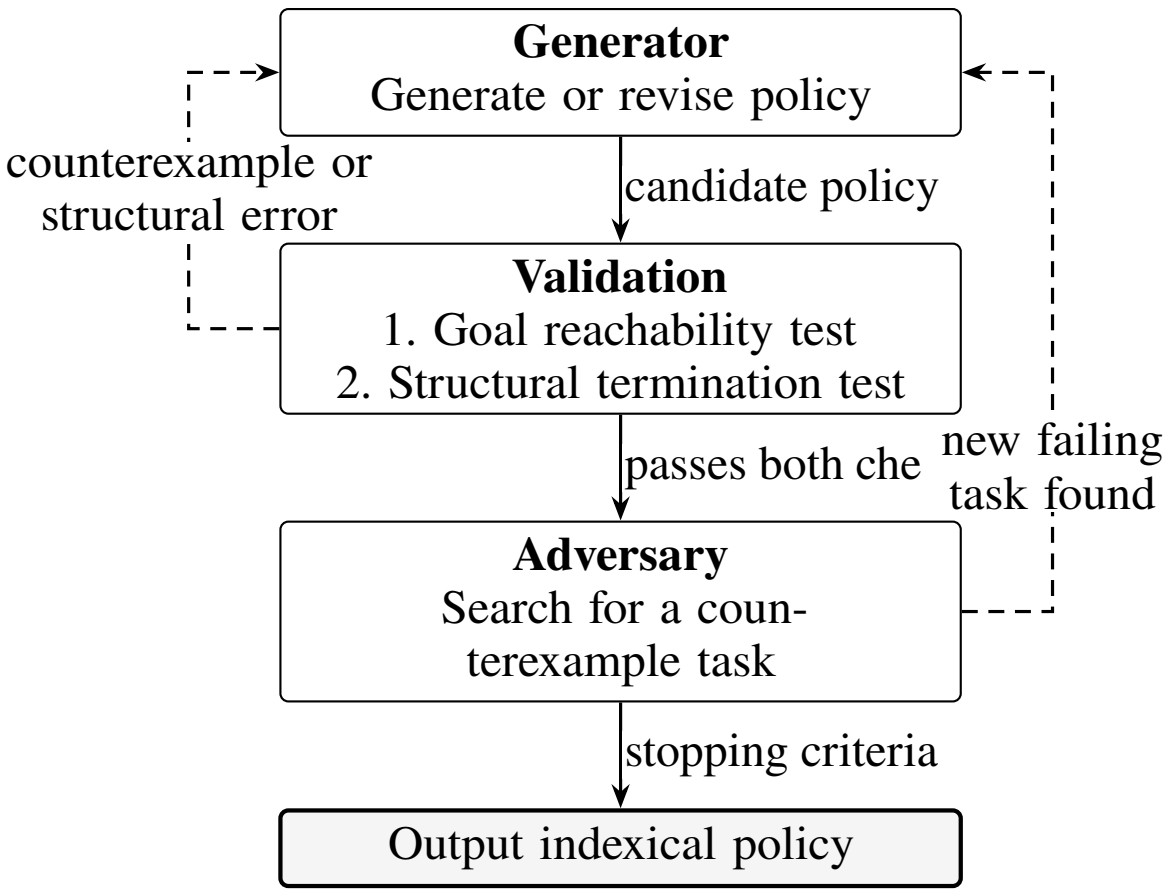
\begin{figure}[t]
  \centering
  \begin{tikzpicture}[
  >={Stealth[length=1.6mm]},
  process/.style={draw,rounded corners=1.5pt,minimum height=5mm,text width=42mm,align=center,font=\small,inner xsep=1.5mm,inner ysep=1mm},
  output/.style={process,fill=black!4,line width=.8pt},
  edge/.style={->,semithick},
  feedback/.style={->,semithick,densely dashed},
  note/.style={font=\small,fill=white,inner sep=.5pt,align=center},
]
  \node[process] (generator) {\textbf{Generator}\\Generate or revise policy};
  \node[process,below=7mm of generator] (validation) {\textbf{Validation}\\1. Goal reachability test\\2. Structural termination test};
  \node[process,below=7mm of validation] (adversary) {\textbf{Adversary}\\Search for a counterexample task};
  \node[output,below=7mm of adversary] (policy) {Output indexical policy};

  \draw[edge] (generator) -- node[note,right] {candidate policy} (validation);
  \draw[edge] (validation) -- node[note,right] {passes both checks} (adversary);
  \draw[edge] (adversary) -- node[note,right] {stopping criteria} (policy);

  \coordinate (validation-feedback) at ([xshift=-6mm]validation.west);
  \coordinate (validation-top) at (validation-feedback |- generator.west);
  \draw[feedback] (validation.west) -- (validation-feedback) -- (validation-top) -- (generator.west);
  \node[note,text width=25mm] at ($(validation-feedback)!0.55!(validation-top)$) {counterexample or\\structural error};

  \coordinate (adversary-feedback) at ([xshift=6mm]adversary.east);
  \coordinate (adversary-top) at (adversary-feedback |- generator.east);
  \draw[feedback] (adversary.east) -- (adversary-feedback) -- (adversary-top) -- (generator.east);
  \node[note,text width=17mm] at ($(adversary-feedback)!0.27!(adversary-top)$) {new failing\\task found};
\end{tikzpicture}
  \caption{
    Counterexample-guided learning of an indexical policy.
    Validation checks closure on the cumulative training tasks and task-independent structural termination; a candidate proceeds unless a check finds a counterexample, so closure is established for tasks whose check completes.
    Dashed arrows return counterexamples or structural diagnostics.
  }
  \label{fig:learning-workflow}
\end{figure}

\section{Learning Indexical Policies with LLMs}

Previous symbolic approaches learn standard, non-indexical policies \cite{bonet-et-al-aaai2019,frances-et-al-aaai2021}.
They construct a finite candidate-feature pool and use combinatorial optimization to select features and rules inducing a closed, acyclic policy on training tasks.
This bottom-up approach scales poorly: the pool grows exponentially with its syntactic-complexity bound, making more complex features unavailable, while optimization grows with both the pool and sampled transitions.
Indexical policies compound both bottlenecks, motivating a different approach.

We therefore adapt the LLM-based, counterexample-guided learning approach of \inlinecite{drexler-et-al-aaai2027a}, adding the hybrid termination check and a preference for small recurrent components.
Rather than enumerate an exhaustive feature pool, an LLM constructs features and policy rules on demand, while symbolic tools evaluate each candidate and provide refinement feedback when a check fails.
An \emph{orchestrator} manages two persistent LLM agents: a \emph{generator} and an \emph{adversary}.
The generator proposes or revises a policy.

The orchestrator enforces two complementary validation obligations.
First, it checks closure on every cumulative training task: every finite maximal policy trajectory must reach the goal.
Second, it applies the structural termination test from the preceding section.
A policy is accepted when both tests pass; otherwise, the generator receives a detailed failure report.
A task-level report gives an open state or a state cycle, each with a policy-compatible trajectory to it; for an open state, it adds its successors, the feature valuations, and a plan to the goal.
A structural-termination diagnostic instead gives residual rules after incomplete elimination or a surviving cycle in the abstract mode-valuation graph produced by complete \sieve.
The generator uses the report to revise its proposal into a new candidate policy.
Every revision is checked against all accumulated tasks and for structural termination.
Only candidates passing both obligations enter the adversary step.
On each entry, the adversary has up to three attempts to find a new solvable task on which the policy fails.
In each attempt, it proposes task-generation settings that the orchestrator instantiates for 30 seeds each and checks.
Such a task is added to the training set and reported to the generator.
If all three attempts are counterexample-free, the candidate policy is accepted and returned.
Figure~\ref{fig:learning-workflow} provides an overview.
The generator prompt includes the indexical-policy syntax and semantics defined in the background and three soft design preferences: keep features syntactically simple, expose phase structure through operating modes to keep Boolean and numerical support small in recurrent components, and prefer do rules \suppcite{\S S7}.

\nosectionappendix
\begin{toappendix}
  \apxsection{Experimental Details}
  \label{supp:experimental-details}

  \apxsubsection{Training and Held-Out Task Sizes}
  \label{supp:task-sizes}

  Table~\ref{tab:task-sizes} gives the per-domain object-count ranges used
  during learning and held-out evaluation.

  \begin{table}[t]
    \centering
    \footnotesize
\begin{tabular}{@{}lll@{}}
\toprule
\colDomain & Training & Held-out test \\
\midrule
Barman & $[13, 13]$ & $[24, 155]$ \\
Blocks-3 & $[2, 4]$ & $[14, 113]$ \\
Blocks-4 & $[2, 4]$ & $[33, 42]$ \\
Childsnack & $[9, 13]$ & $[33, 165]$ \\
Delivery & $[6, 11]$ & $[11, 258]$ \\
Driverlog & $[5, 6]$ & $[9, 18]$ \\
Ferry & $[3, 4]$ & $[33, 102]$ \\
Floortile & $[5, 14]$ & $[15, 61]$ \\
Goldminer & $[6, 9]$ & $[110, 1892]$ \\
Grid & $[6, 8]$ & $[31, 136]$ \\
Gripper & $[5, 7]$ & $[12, 113]$ \\
Hiking-Bin. & $[8, 13]$ & $[28, 59]$ \\
Logistics & $[6, 10]$ & $[8, 200]$ \\
Miconic & $[2, 3]$ & $[11, 50]$ \\
Satellite & $[5, 6]$ & $[15, 118]$ \\
\bottomrule
\end{tabular}

    \caption{
      Object-count ranges for cumulative training and held-out tasks.
      Cells report $[\min,\max]$, including domain constants.
    }
    \label{tab:task-sizes}
  \end{table}

  \apxsubsection{Run Configuration}
  \label{supp:run-configuration}

  All 15 learning sessions used the configuration below, as recorded in their
  run logs; the domain, the run identifier, and local paths are omitted. The
  adversary's three attempts per entry are \texttt{adversary\_max\_rounds}, and
  the 30 seeds per task-generation setting are
  \texttt{adversary\_max\_seed\_attempts}.

  \medskip
  \noindent
  \begin{minipage}[t]{0.49\textwidth}
\begin{lstlisting}[style=source, frame=none, lastline=23]
{
  "backend": "codex",
  "model": "gpt-5.6-sol",
  "reasoning_effort": "max",
  "unsolvability_classifier_file": null,
  "validation_max_num_states": 1000000,
  "validation_num_rollouts": 1,
  "execute_max_time_s": 60.0,
  "prove_max_time_s": 60.0,
  "solvability_max_num_states": 1000000,
  "solvability_max_time_s": 60.0,
  "solution_witness": true,
  "witness_trace": true,
  "plan_trace": true,
  "successors": true,
  "termination_witness": true,
  "termination_timeout_s": 300.0,
  "termination_max_features": 10,
  "termination_use_incomplete_preprocessing": true,
  "generator_max_iters": 10,
  "generator_max_repeat_failures": 3,
  "generator_max_redesign_escalations": 2,
  "adversary_num_configs": 3,
\end{lstlisting}
  \end{minipage}\hfill
  \begin{minipage}[t]{0.49\textwidth}
\begin{lstlisting}[style=source, frame=none, firstline=24]
  "adversary_task_seed_start": 0,
  "adversary_max_seed_attempts": 30,
  "adversary_batch_size": 1,
  "adversary_max_unverifiable_tasks": 30,
  "adversary_max_iters": 50,
  "adversary_max_rounds": 3,
  "adversary_max_unverifiable_rounds": 2,
  "test_data_target_tasks": 100,
  "test_data_batch_size": 10,
  "test_data_max_iters": 20,
  "gan_max_rounds": 12,
  "run_watchdog_s": 0.0,
  "run_max_node_steps": 5000,
  "agent_workspace_timeout_s": 1800.0,
  "agent_timeout_s": 1800.0,
  "agent_max_retries": 4,
  "agent_retry_wait_s": 20.0,
  "agent_session": true,
  "syntax_repair_max_attempts": 5,
  "agent_dry_run_dir": null,
  "run_root": "runs",
  "output_format": "psv"
}
\end{lstlisting}
  \end{minipage}
\end{toappendix}

\begin{table}[t]
  \centering
  \small
\setlength{\tabcolsep}{5pt}
\begin{tabular}{@{}l*{6}{r}@{}}
\toprule
\multirow{2}{*}{\colDomain}
    & \multicolumn{2}{c}{\lama}
    & \multicolumn{2}{c}{\bfws}
    & \multicolumn{2}{c}{\ip} \\
\cmidrule(lr){2-3}\cmidrule(lr){4-5}\cmidrule(l){6-7}
    & \colS & \colT & \colS & \colT & \colS & \colT \\
    \midrule
    Barman      \numtasks{100} & 61 & 2.61 & 38 & 58.45 & \textbf{100} & 0.17 \\
    Blocks-3    \numtasks{100} & \textbf{100} & 6.43 & 39 & 55.28 & \textbf{100} & 0.85 \\
    Blocks-4    \numtasks{100} & \textbf{100} & 0.77 & 99 & 2.06 & \textbf{100} & 0.15 \\
    Childsnack  \numtasks{100} & 74 & 4.02 & 69 & 5.48 & \textbf{100} & 5.78 \\
    Delivery    \numtasks{100} & \textbf{100} & 0.22 & \textbf{100} & 0.06 & \textbf{100} & 0.12 \\
    Driverlog   \numtasks{100} & \textbf{100} & 0.16 & \textbf{100} & 0.02 & \textbf{100} & 0.10 \\
    Ferry       \numtasks{100} & \textbf{100} & 0.72 & \textbf{100} & 0.25 & \textbf{100} & 0.20 \\
    Floortile   \numtasks{100} & 54 & 0.69 & 39 & 0.59 & \textbf{100} & 0.18 \\
    Goldminer   \numtasks{100} & 5 & 1.23 & 46 & 3.74 & \textbf{100} & 3.96 \\
    Grid        \numtasks{100} & 69 & 2.49 & 58 & 24.98 & \textbf{100} & 0.27 \\
    Gripper     \numtasks{100} & \textbf{100} & 0.23 & \textbf{100} & 0.21 & \textbf{100} & 0.31 \\
    Hiking-Bin. \numtasks{100} & \textbf{100} & 23.53 & 90 & 19.83 & \textbf{100} & 2.61 \\
    Logistics   \numtasks{100} & \textbf{100} & 0.60 & 99 & 0.97 & \textbf{100} & 0.25 \\
    Miconic     \numtasks{100} & \textbf{100} & 0.17 & \textbf{100} & 0.03 & \textbf{100} & 0.14 \\
    Satellite   \numtasks{100} & \textbf{100} & 1.01 & \textbf{100} & 3.31 & \textbf{100} & 0.48 \\
\midrule
    Total       \numtasks{1500} & 1263 & 1.03 & 1177 & 1.45 & \textbf{1500} & 0.39 \\
\bottomrule
\end{tabular}

  \caption{
    Held-out results on 100 tasks per domain.
    \emph{\colS{}} is the number solved.
    \emph{\colT{}} is the geometric-mean runtime (s) over tasks solved by all three methods; the total row is the pooled geometric mean.
    Bold marks the best coverage.
  }
  \label{tab:testing}
\end{table}

\begin{table*}[t]
    \centering
    \setlength{\tabcolsep}{3.325pt}
    \small
\begin{tabular}{@{}l*{2}{W{r}{.7em}}*{2}{W{r}{2.1em}}@{\hspace{4pt}}*{5}{W{r}{1.2em}}*{2}{W{r}{2.1em}}*{3}{W{r}{1.2em}}*{4}{W{r}{1.2em}}@{\hspace{4pt}}*{2}{r}@{\hspace{4pt}}*{2}{W{c}{3.3em}}@{}}
    \toprule
    & \multicolumn{4}{c}{Learning}
    & \multicolumn{14}{c}{Indexical Policy (IP)}
    & \multicolumn{2}{c}{Termination}
    & \multicolumn{2}{c}{Validation} \\
    \cmidrule(l{2pt}r{2pt}){2-5}\cmidrule(l{2pt}r{2pt}){6-19}\cmidrule(l{2pt}r{2pt}){20-21}\cmidrule(l{2pt}){22-23}
    \colDomain
    & \multicolumn{1}{c}{\colG} & \multicolumn{1}{c}{\colA} & \multicolumn{1}{c}{\colTag} & \multicolumn{1}{c}{\colTnon}
    & \multicolumn{1}{c}{\colF} & \multicolumn{1}{c}{\colFC} & \multicolumn{1}{c}{\colFR} & \multicolumn{1}{c}{\colFB} & \multicolumn{1}{c}{\colFN}
    & \multicolumn{1}{c}{\colCmax} & \multicolumn{1}{c}{\colCsum}
    & \multicolumn{1}{c}{\colQ} & \multicolumn{1}{c}{\colZC} & \multicolumn{1}{c}{\colZR} & \multicolumn{1}{c}{\colR} & \multicolumn{1}{c}{\colRD} & \multicolumn{1}{c}{\colRP} & \multicolumn{1}{c}{\colRL}
    & \multicolumn{1}{c}{\colMethod} & \multicolumn{1}{c}{\colTST}
    & \colPv & \colEx \\
    \midrule
    Barman       & 1 & 1 & 1288 & 939 & 26 & 19 & 1 & 4 & 2 & 18 & 138 & 18 & 1 & 1 & 22 & 20 & 0 & 2 & Inc. & 0.22 & $187$ & $187$ \\
    Blocks-3     & 1 & 1 & 709 & 349 & 4 & 2 & 0 & 0 & 2 & 5 & 11 & 2 & 0 & 0 & 3 & 2 & 1 & 0 & Inc. & 0.21 & $335$ & $335$ \\
    Blocks-4     & 1 & 1 & 702 & 2261 & 6 & 2 & 2 & 0 & 2 & 10 & 28 & 6 & 0 & 1 & 7 & 4 & 1 & 2 & Inc. & 0.13 & $315^{+20}$ & $335$ \\
    Childsnack   & 1 & 1 & 752 & 7233 & 12 & 10 & 0 & 1 & 1 & 7 & 35 & 15 & 3 & 0 & 16 & 10 & 0 & 6 & Inc. & 0.14 & $90^{+117}$ & $207$ \\
    Delivery     & 1 & 1 & 542 & 108 & 10 & 7 & 0 & 0 & 3 & 10 & 37 & 5 & 3 & 0 & 7 & 4 & 0 & 3 & Inc. & 0.15 & $352$ & $352$ \\
    Driverlog    & 7 & 2 & 3213 & 763 & 21 & 13 & 0 & 2 & 6 & 13 & 132 & 18 & 4 & 0 & 26 & 14 & 3 & 9 & Inc. & 0.16 & $222$ & $222$ \\
    Ferry        & 1 & 1 & 654 & 4239 & 8 & 5 & 0 & 2 & 1 & 6 & 31 & 5 & 1 & 0 & 7 & 4 & 0 & 3 & Inc. & 0.13 & $344^{+57}$ & $401$ \\
    Floortile    & 4 & 2 & 2647 & 3612 & 15 & 6 & 1 & 5 & 3 & 35 & 190 & 5 & 2 & 1 & 10 & 1 & 4 & 5 & Inc. & 0.14 & $263^{+27}$ & $290$ \\
    Goldminer    & 2 & 1 & 1175 & 4331 & 8 & 3 & 0 & 0 & 5 & 10 & 31 & 5 & 0 & 0 & 10 & 10 & 0 & 0 & Inc. & 0.15 & $285$ & $285$ \\
    Grid         & 1 & 1 & 1372 & 66 & 8 & 1 & 0 & 1 & 6 & 28 & 105 & 5 & 0 & 0 & 10 & 9 & 1 & 0 & Inc. & 0.22 & $127$ & $127$ \\
    Gripper      & 1 & 1 & 510 & 98 & 6 & 3 & 0 & 0 & 3 & 4 & 11 & 2 & 0 & 0 & 5 & 5 & 0 & 0 & Comp. & 0.17 & $8^{+1}$ & $9$ \\
    Hiking-Bin.  & 2 & 2 & 1013 & 158 & 10 & 4 & 1 & 3 & 2 & 9 & 61 & 12 & 1 & 1 & 16 & 10 & 0 & 6 & Inc. & 0.16 & $72$ & $72$ \\
    Logistics    & 1 & 1 & 1410 & 133 & 15 & 11 & 1 & 2 & 1 & 10 & 63 & 20 & 4 & 1 & 23 & 13 & 0 & 10 & Inc. & 0.19 & $285$ & $285$ \\
    Miconic      & 1 & 1 & 708 & 57 & 7 & 2 & 0 & 2 & 3 & 17 & 59 & 2 & 1 & 0 & 4 & 2 & 1 & 1 & Inc. & 0.22 & $136$ & $136$ \\
    Satellite    & 2 & 1 & 1127 & 872 & 17 & 10 & 2 & 3 & 2 & 6 & 68 & 10 & 2 & 1 & 14 & 8 & 0 & 6 & Inc. & 0.18 & $239^{+6}$ & $245$ \\
    \bottomrule
\end{tabular}

    \caption{
      Final learned indexical policies, including synthesis effort, policy structure, termination certification, and validation.
      \emph{\colG{}} and \emph{\colA{}} count generator iterations and adversarial rounds; \emph{\colTag{}} and \emph{\colTnon{}} are aggregate agentic and non-agentic wall-clock times (s).
      \emph{\colF{}} counts feature declarations: concept (\emph{\colFC{}}), role (\emph{\colFR{}}), Boolean (\emph{\colFB{}}), and numerical (\emph{\colFN{}}); only the latter two belong to $\features$.
      \emph{\colCmax{}} and \emph{\colCsum{}} give maximum and total syntactic feature complexity.
      \emph{\colQ{}}, \emph{\colZC{}}, and \emph{\colZR{}} count memory states, concept registers, and role registers.
      \emph{\colR{}}, \emph{\colRD{}}, \emph{\colRP{}}, and \emph{\colRL{}} count total, \texttt{do}, policy, and \texttt{load} rules.
      \emph{\colMethod{}} is incomplete elimination (Inc.) or complete residual-SCC analysis (Comp.); \emph{\colTST{}} is the wall-clock time (s) of the final check, including process startup.
      \emph{\colPv{}} and \emph{\colEx{}} report outcomes as $x^{+r}$: $x$ attempts succeed and $r$ reach the resource limit; $+r$ is omitted when $r=0$.
    }
    \label{tab:learning}
\end{table*}

\begin{toappendix}
  \apxsection{Structural Termination Implementation and Evaluation}
  \label{supp:structural-termination}
  \begin{table}
    \centering
    \footnotesize
\begin{tabular}{@{}llrr@{}}
\toprule
\colIE & \colSCC & \colIECertified & \colTotalTime \\
\midrule
No  & No  & -- & 0.12 \\
No  & Yes & -- & 0.11 \\
Yes & No  &  0 & 0.02 \\
Yes & Yes & 20 & 0.02 \\
\bottomrule
\end{tabular}

    \caption{
      Ablation of the verifier on 27 distinct policies; every configuration returns 21 positive and 6 negative verdicts without timing out.
      \emph{\colIE{}} enables rule elimination, and \emph{\colSCC{}} enables SCC decomposition of the mode graph.
      \emph{\colIECertified{}} counts policies certified by rule elimination; ``--'' indicates that this stage is disabled.
      \emph{\colTotalTime{}} is total verifier time in seconds.
    }
    \label{tab:termination-configurations}
  \end{table}
\end{toappendix}

\begin{toappendix}
  \apxsection{Language Ablation}
  \label{supp:language-ablation}

  Table~\ref{tab:language-ablation} reports the policies learned by the same
  workflow when the policy language is restricted.

  \begin{table*}
    \centering
    \setlength{\tabcolsep}{4pt}
    \small
\begin{tabular}{@{}l*{5}{r}c@{\hspace{6pt}}*{5}{r}c@{\hspace{6pt}}*{5}{r}c@{}}
    \toprule
    & \multicolumn{6}{c}{Indexical}
    & \multicolumn{6}{c}{Sketch rules}
    & \multicolumn{6}{c}{Standard} \\
    \cmidrule(l{2pt}r{2pt}){2-7}\cmidrule(l{2pt}r{2pt}){8-13}\cmidrule(l{2pt}){14-19}
    \colDomain
    & \multicolumn{1}{c}{\colG} & \multicolumn{1}{c}{\colQ} & \multicolumn{1}{c}{\colF} & \multicolumn{1}{c}{\colCmax} & \multicolumn{1}{c}{\colCsum} & \multicolumn{1}{c}{\colMethod}
    & \multicolumn{1}{c}{\colG} & \multicolumn{1}{c}{\colQ} & \multicolumn{1}{c}{\colF} & \multicolumn{1}{c}{\colCmax} & \multicolumn{1}{c}{\colCsum} & \multicolumn{1}{c}{\colMethod}
    & \multicolumn{1}{c}{\colG} & \multicolumn{1}{c}{\colQ} & \multicolumn{1}{c}{\colF} & \multicolumn{1}{c}{\colCmax} & \multicolumn{1}{c}{\colCsum} & \multicolumn{1}{c}{\colMethod} \\
    \midrule
    Barman       & 1 & 18 & 26 & 18 & 138 & Inc. & 3 & 17 & 12 & 29 & 103 & Inc. & 4 & 1 & 10 & 43 & 235 & Comp. \\
    Blocks-3     & 1 & 2 & 4 & 5 & 11 & Inc. & 1 & 1 & 2 & 10 & 12 & Inc. & 1 & 1 & 2 & 12 & 20 & Inc. \\
    Blocks-4     & 1 & 6 & 6 & 10 & 28 & Inc. & 1 & 6 & 7 & 13 & 33 & Inc. & 1 & 1 & 4 & 17 & 41 & Inc. \\
    Childsnack   & 1 & 15 & 12 & 7 & 35 & Inc. & 2 & 10 & 7 & 16 & 51 & Inc. & 1 & 1 & 8 & 16 & 52 & Comp. \\
    Delivery     & 1 & 5 & 10 & 10 & 37 & Inc. & 1 & 3 & 4 & 14 & 35 & Inc. & 1 & 1 & 4 & 15 & 36 & Inc. \\
    Driverlog    & 7 & 18 & 21 & 13 & 132 & Inc. & 1 & 14 & 16 & 30 & 197 & Inc. & 6 & 1 & 10 & 118 & 375 & Comp. \\
    Ferry        & 1 & 5 & 8 & 6 & 31 & Inc. & 1 & 4 & 4 & 11 & 24 & Inc. & 1 & 1 & 4 & 7 & 19 & Inc. \\
    Floortile    & 4 & 5 & 15 & 35 & 190 & Inc. & 2 & 2 & 8 & 24 & 93 & Inc. & 4 & 1 & 6 & 49 & 202 & Inc. \\
    Goldminer    & 2 & 5 & 8 & 10 & 31 & Inc. & 1 & 4 & 6 & 7 & 21 & Inc. & 1 & 1 & 7 & 9 & 33 & Comp. \\
    Grid         & 1 & 5 & 8 & 28 & 105 & Inc. & 3 & 7 & 8 & 28 & 77 & Inc. & 1 & 1 & 10 & 27 & 142 & Comp. \\
    Gripper      & 1 & 2 & 6 & 4 & 11 & Comp. & 1 & 4 & 3 & 5 & 11 & Inc. & 1 & 1 & 3 & 4 & 10 & Inc. \\
    Hiking-Bin.  & 2 & 12 & 10 & 9 & 61 & Inc. & 2 & 6 & 10 & 31 & 186 & Inc. & 3 & 1 & 10 & 27 & 138 & Inc. \\
    Logistics    & 1 & 20 & 15 & 10 & 63 & Inc. & 1 & 13 & 10 & 11 & 81 & Inc. & 2 & 1 & 9 & 77 & 256 & Inc. \\
    Miconic      & 1 & 2 & 7 & 17 & 59 & Inc. & 1 & 2 & 4 & 10 & 24 & Inc. & 1 & 1 & 3 & 15 & 19 & Inc. \\
    Satellite    & 2 & 10 & 17 & 6 & 68 & Inc. & 4 & 1 & 9 & 26 & 104 & Comp. & 1 & 1 & 7 & 20 & 75 & Inc. \\
    \midrule
    Sum          & 27 & 130 & 173 & 188 & 1000 & 1 & 25 & 94 & 110 & 265 & 1052 & 1 & 29 & 15 & 97 & 456 & 1653 & 5 \\
    \bottomrule
\end{tabular}

    \caption{
      Ablation of the policy language with one learning session per domain and configuration.
      \emph{Indexical} is the full language, \emph{Sketch rules} disallows rules with concrete actions, and \emph{Standard} additionally restricts policies to a single mode without registers.
      \emph{\colG{}} is the number of generator iterations, \emph{\colQ{}} the number of modes, \emph{\colF{}} the number of features, and \emph{\colCmax{}} and \emph{\colCsum{}} the maximum and total feature complexity.
      \emph{\colMethod{}} reports whether rule elimination certified termination (Inc.) or complete \sieve was required (Comp.).
      The last row sums each column over the domains and counts the policies that required complete \sieve.
    }
    \label{tab:language-ablation}
  \end{table*}
\end{toappendix}

\begin{toappendix}
  \apxsection{Plan Quality}
  \label{supp:plan-quality}

  Table~\ref{tab:plan-quality} extends Table~\ref{tab:testing} with the plan quality of \ip.

  \begin{table*}
    \centering
    \small
\begin{tabular}{@{}l*{9}{r}@{}}
\toprule
\multirow{2}{*}{\colDomain}
    & \multicolumn{2}{c}{\lama}
    & \multicolumn{2}{c}{\bfws}
    & \multicolumn{2}{c}{\ip}
    & \multicolumn{3}{c}{\ip cost ratio} \\
\cmidrule(lr){2-3}\cmidrule(lr){4-5}\cmidrule(lr){6-7}\cmidrule(l){8-10}
    & \colS & \colT & \colS & \colT & \colS & \colT & $n$ & Med. & Max \\
    \midrule
    Barman      \numtasks{100} & 61 & 2.61 & 38 & 58.45 & \textbf{100} & 0.17 & 34 & 1.03 & 1.39 \\
    Blocks-3    \numtasks{100} & \textbf{100} & 6.43 & 39 & 55.28 & \textbf{100} & 0.85 & 39 & 0.90 & 1.11 \\
    Blocks-4    \numtasks{100} & \textbf{100} & 0.77 & 99 & 2.06 & \textbf{100} & 0.15 & 99 & 0.89 & 1.26 \\
    Childsnack  \numtasks{100} & 74 & 4.02 & 69 & 5.48 & \textbf{100} & 5.78 & 69 & 1.00 & 1.00 \\
    Delivery    \numtasks{100} & \textbf{100} & 0.22 & \textbf{100} & 0.06 & \textbf{100} & 0.12 & 100 & 1.00 & 1.64 \\
    Driverlog   \numtasks{100} & \textbf{100} & 0.16 & \textbf{100} & 0.02 & \textbf{100} & 0.10 & 100 & 1.72 & 2.20 \\
    Ferry       \numtasks{100} & \textbf{100} & 0.72 & \textbf{100} & 0.25 & \textbf{100} & 0.20 & 100 & 1.09 & 1.14 \\
    Floortile   \numtasks{100} & 54 & 0.69 & 39 & 0.59 & \textbf{100} & 0.18 & 36 & 1.16 & 1.66 \\
    Goldminer   \numtasks{100} & 5 & 1.23 & 46 & 3.74 & \textbf{100} & 3.96 & 5 & 14.58 & 102.76 \\
    Grid        \numtasks{100} & 69 & 2.49 & 58 & 24.98 & \textbf{100} & 0.27 & 49 & 1.03 & 3.39 \\
    Gripper     \numtasks{100} & \textbf{100} & 0.23 & \textbf{100} & 0.21 & \textbf{100} & 0.31 & 100 & 1.00 & 1.00 \\
    Hiking-Bin. \numtasks{100} & \textbf{100} & 23.53 & 90 & 19.83 & \textbf{100} & 2.61 & 90 & 1.16 & 1.38 \\
    Logistics   \numtasks{100} & \textbf{100} & 0.60 & 99 & 0.97 & \textbf{100} & 0.25 & 99 & 1.18 & 1.67 \\
    Miconic     \numtasks{100} & \textbf{100} & 0.17 & \textbf{100} & 0.03 & \textbf{100} & 0.14 & 100 & 0.87 & 1.04 \\
    Satellite   \numtasks{100} & \textbf{100} & 1.01 & \textbf{100} & 3.31 & \textbf{100} & 0.48 & 100 & 1.00 & 1.30 \\
\midrule
    Total       \numtasks{1500} & 1263 & 1.03 & 1177 & 1.45 & \textbf{1500} & 0.39 & 1120 & 1.02 & 102.76 \\
\bottomrule
\end{tabular}

    \caption{
      Held-out results of Table~\ref{tab:testing} with plan quality.
      The \ip cost ratio divides the cost of each \ip plan by the cost of the cheaper of the LAMA (first plan) and BFWS plans, over the $n$ tasks solved by all three methods; \emph{Med.} and \emph{Max} are its median and maximum.
      The last row pools all commonly solved tasks.
    }
    \label{tab:plan-quality}
  \end{table*}
\end{toappendix}

\section{Experiments}

We address three questions:
Can counterexample-guided synthesis produce indexical policies that pass the goal reachability and structural termination checks?
How effectively can the hybrid verifier certify them?
And do the resulting policies generalize to held-out tasks, relative to LAMA and BFWS?

The experiments cover 15 tractable IPC STRIPS domains with predicates of arity at most 2 (Table~\ref{tab:learning}; none excluded after selection), using PDDL generators \cite{seipp-et-al-zenodo2022}.
We run one learning session per domain.
The generator and adversary are persistent Codex agents using GPT-5.6 Sol with maximum reasoning effort; with low effort, two reruns learned policies in only 12 and 13 domains, with more iterations (Barman: 9 vs.\ 1) and more complex features (total 1,321 vs.\ 796).
All stages use fixed resource limits; reaching a limit makes the corresponding check or adversarial attempt inconclusive rather than a failure.

After learning, the final policy for each domain is evaluated on 100 held-out tasks from that domain.
These results never feed back into synthesis.
The held-out tasks require substantial size extrapolation: in every domain, the largest held-out task has at least 3 times as many objects as the largest training task, with the factor exceeding 210 in Goldminer \suppcite{Table~S1}.
We compare the indexical policies (\ip) with LAMA \cite{richter-westphal-jair2010} and BFWS \cite{lipovetzky-geffner-aaai2017}.
Coverage is the primary measure; runtime is reported only over commonly solved tasks.
Limits per task are 30 minutes and 8 GB.

\subsection{Results}

We learned one \ip for each of 15 domains.
All final policies passed structural termination; no validation check found a failure.
Reachability was established for 3,260 tasks but was inconclusive for 228 due to resource limits.
Of 15 learning sessions, 8 met the stopping criterion; the other 7 ended inconclusively: 6 because the final adversarial attempt reached its resource limit, and Grid because it produced no new solvable task.
These outcomes neither refute final policies nor establish that the adversary exhausted relevant counterexamples.

Table~\ref{tab:learning} shows that synthesis generally required little revision.
10 domains needed 1 generator iteration, and 12 entered the adversary step only once.
Driverlog was the main outlier, with 7 generator iterations; Driverlog, Floortile, and Hiking-Bin.\ each entered the adversary step 2 times.
The final policies contain 4--26 feature declarations, 2--20 operating modes, and 3--26 rules.
11 use at least 1 register.
In 9 policies, every state-changing rule is a \texttt{do} rule, as the prompt prefers.
Learning took at most 134 minutes (Childsnack).

We evaluate four verifier configurations on all 27 candidate policies produced during learning.
All return the same 21 positive and 6 negative verdicts without timeouts, so the ablation measures rule-elimination effectiveness rather than whether the complete verifier reaches a verdict.
Without rule elimination, verification takes 0.12 seconds without SCC decomposition and 0.11 with it; enabling elimination reduces both to 0.02 seconds.
Global rule elimination certifies none of the 21 terminating candidates, whereas SCC-local elimination certifies 20.
Complete \sieve is required for the remaining positive candidate, Gripper, and the 6 negative candidates.
Thus, SCC decomposition substantially strengthens rule elimination, while the complete phase handles the residual cases.
Restricting the language to sketch rules and then to standard policies raises total feature complexity from 1,000 to 1,052 to 1,653, and the number of policies requiring complete \sieve from 1 to 1 to 5; complete results of both ablations are online \suppcite{\S\S S3--S4}.

The final policies solve all 1,500 held-out tasks, versus 1,263 for LAMA and 1,177 for BFWS.
They attain maximum coverage in every domain, uniquely in 5.
On tasks solved by all 3 methods, aggregate geometric-mean runtimes including preprocessing are 0.39 seconds for \ip, 1.03 for LAMA, and 1.45 for BFWS, and the median ratio of \ip plan cost to the better baseline is 1.02.
\ip is fastest in 9 domains and slowest in 3.
Moreover, \ip performs no search: it greedily follows accepted transitions and reports a terminal non-goal state as failure.
Thus, coverage extends to larger tasks.

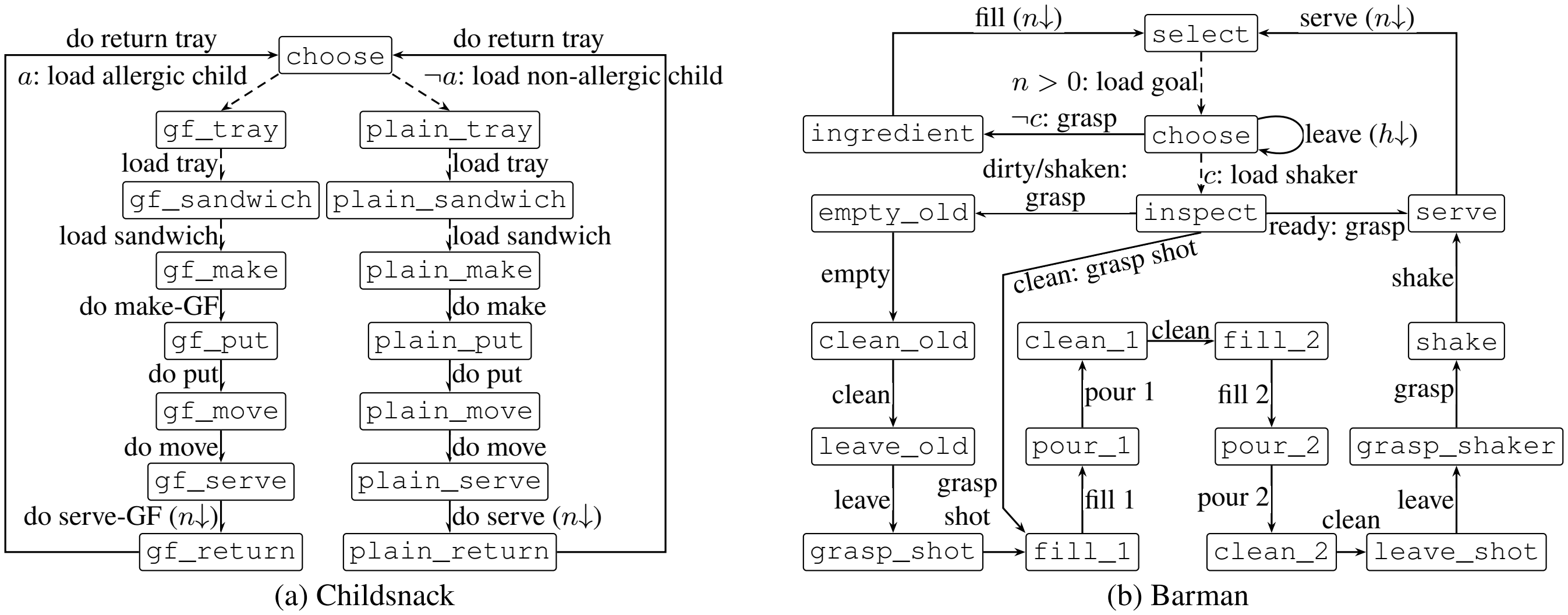
\begin{figure*}[t]
  \centering
  \begin{minipage}[t]{0.48\textwidth}
    \centering
      \begin{tikzpicture}[
    >={Stealth[length=1.25mm]},
    state/.style={draw,rounded corners=1pt,minimum height=4.2mm,
                  inner xsep=2pt,inner ysep=1pt,font=\small\ttfamily},
    load/.style={->,densely dashed,semithick},
    do/.style={->,semithick},
    rule/.style={font=\small,fill=white,inner sep=.4pt},
  ]
    \node[state] (choose) at (0,0) {choose};

    \node[state] (gf-tray)     at (-1.3,-.85) {gf\_tray};
    \node[state] (gf-sandwich) at (-1.3,-1.65) {gf\_sandwich};
    \node[state] (gf-make)     at (-1.3,-2.45) {gf\_make};
    \node[state] (gf-put)      at (-1.3,-3.25) {gf\_put};
    \node[state] (gf-move)     at (-1.3,-4.05) {gf\_move};
    \node[state] (gf-serve)    at (-1.3,-4.85) {gf\_serve};
    \node[state] (gf-return)   at (-1.3,-5.65) {gf\_return};

    \node[state] (plain-tray)     at (1.3,-.85) {plain\_tray};
    \node[state] (plain-sandwich) at (1.3,-1.65) {plain\_sandwich};
    \node[state] (plain-make)     at (1.3,-2.45) {plain\_make};
    \node[state] (plain-put)      at (1.3,-3.25) {plain\_put};
    \node[state] (plain-move)     at (1.3,-4.05) {plain\_move};
    \node[state] (plain-serve)    at (1.3,-4.85) {plain\_serve};
    \node[state] (plain-return)   at (1.3,-5.65) {plain\_return};

    \draw[load] (choose.south west) --
      node[rule,above left] {$a$: load allergic child} (gf-tray.north);
    \draw[load] (gf-tray) -- node[rule,left] {load tray} (gf-sandwich);
    \draw[load] (gf-sandwich) -- node[rule,left] {load sandwich} (gf-make);
    \draw[do] (gf-make) -- node[rule,left] {do make-GF} (gf-put);
    \draw[do] (gf-put) -- node[rule,left] {do put} (gf-move);
    \draw[do] (gf-move) -- node[rule,left] {do move} (gf-serve);
    \draw[do] (gf-serve) -- node[rule,left] {do serve-GF ($n\mminus$)} (gf-return);

    \draw[load] (choose.south east) -- node[rule,above right] {$\neg a$: load non-allergic child} (plain-tray.north);
    \draw[load] (plain-tray) -- node[rule,right] {load tray} (plain-sandwich);
    \draw[load] (plain-sandwich) -- node[rule,right] {load sandwich} (plain-make);
    \draw[do] (plain-make) -- node[rule,right] {do make} (plain-put);
    \draw[do] (plain-put) -- node[rule,right] {do put} (plain-move);
    \draw[do] (plain-move) -- node[rule,right] {do move} (plain-serve);
    \draw[do] (plain-serve) -- node[rule,right] {do serve ($n\mminus$)} (plain-return);

    \coordinate (gf-lower) at (-3.75,-5.65);
    \coordinate (gf-upper) at (-3.75,0);
    \draw[do] (gf-return.west) -- (gf-lower) -- (gf-upper) --
      node[rule,above] {do return tray} (choose.west);
    \coordinate (plain-lower) at (3.75,-5.65);
    \coordinate (plain-upper) at (3.75,0);
    \draw[do] (plain-return.east) -- (plain-lower) -- (plain-upper) --
      node[rule,above] {do return tray} (choose.east);
  \end{tikzpicture}
    (a)~Childsnack
  \end{minipage}
  \hfill
  \begin{minipage}[t]{0.48\textwidth}
    \centering
      \begin{tikzpicture}[
    >={Stealth[length=1.25mm]},
    state/.style={draw,rounded corners=1pt,minimum height=4.2mm,
                  inner xsep=2pt,inner ysep=1pt,font=\small\ttfamily},
    load/.style={->,densely dashed,semithick},
    do/.style={->,semithick},
    rule/.style={font=\small,fill=white,inner sep=.4pt},
  ]
    \node[state] (select) at (1,.35) {select};
    \node[state] (choose) at (1,-.8) {choose};
    \node[state] (ingredient) at (-2.5,-.8) {ingredient};
    \node[state] (inspect) at (1,-1.7) {inspect};

    \node[state] (recycle-empty) at (-2.5,-1.7) {empty\_old};

    \node[state] (recycle-clean) at (-2.5,-3.15) {clean\_old};
    \node[state] (recycle-leave) at (-2.5,-4.35) {leave\_old};
    \node[state] (build-grasp) at (-2.5,-5.55) {grasp\_shot};

    \node[state] (clean1) at (-.35,-3.15) {clean\_1};
    \node[state] (pour1) at (-.35,-4.35) {pour\_1};
    \node[state] (fill1) at (-.35,-5.55) {fill\_1};

    \node[state] (fill2) at (1.8,-3.15) {fill\_2};
    \node[state] (pour2) at (1.8,-4.35) {pour\_2};
    \node[state] (clean2) at (1.8,-5.55) {clean\_2};

    \node[state] (shake) at (3.9,-3.15) {shake};
    \node[state] (grasp) at (3.9,-4.35) {grasp\_shaker};
    \node[state] (leave) at (3.9,-5.55) {leave\_shot};
    \node[state] (serve) at (3.9,-1.7) {serve};

    \draw[load] (select) -- node[rule,left] {$n>0$: load goal} (choose);
    \path[do] (choose) edge[loop right,looseness=5,min distance=7mm]
      node[rule,right] {leave ($h\mminus$)} (choose);
    \draw[do] (choose.west) -- node[rule,above] {$\neg c$: grasp}
      (ingredient.east);
    \draw[load] (choose) -- node[rule,right] {$c$: load shaker} (inspect);

    \coordinate (ingredient-up) at (-2.5,.35);
    \draw[do] (ingredient.north) -- (ingredient-up) --
      node[rule,above] {fill ($n\mminus$)} (select.west);

    \draw[do] (inspect.west) -- node[rule,above] {\shortstack{dirty/shaken:\\grasp}}
      (recycle-empty.east);
    \coordinate (clean-route) at (-1.25,-5.05);
    \draw[do] (inspect.south) --
      node[rule,below,sloped,pos=.5] {clean: grasp shot}
      (-1.25,-2.4) -- (clean-route) -- (fill1.north west);
    \draw[do] (inspect.east) -- node[rule,below] {ready: grasp} (serve.west);

    \draw[do] (recycle-empty) -- node[rule,left] {empty} (recycle-clean);
    \draw[do] (recycle-clean) -- node[rule,left] {clean} (recycle-leave);
    \draw[do] (recycle-leave) -- node[rule,left] {leave} (build-grasp);
    \draw[do] (build-grasp) -- node[rule,above,yshift=8pt,xshift=-12pt] {\shortstack{grasp\\shot}} (fill1);

    \draw[do] (fill1) -- node[rule,right] {fill 1} (pour1);
    \draw[do] (pour1) -- node[rule,right] {pour 1} (clean1);
    \draw[do] (clean1) -- node[rule,above] {clean} (fill2);
    \draw[do] (fill2) -- node[rule,left] {fill 2} (pour2);
    \draw[do] (pour2) -- node[rule,left] {pour 2} (clean2);
    \draw[do] (clean2) -- node[rule,above,yshift=7pt] {clean} (leave);
    \draw[do] (leave) -- node[rule,left] {leave} (grasp);
    \draw[do] (grasp) -- node[rule,left] {grasp} (shake);
    \draw[do] (shake) -- node[rule,left] {shake} (serve.south);

    \coordinate (serve-up) at (3.9,.35);
    \draw[do] (serve.north) -- (serve-up) --
      node[rule,above] {serve ($n\mminus$)} (select.east);
  \end{tikzpicture}
    (b)~Barman
  \end{minipage}

\caption{
  Learned mode graphs for (a) Childsnack and (b) Barman.
  Dashed edges are \texttt{load} rules and solid edges are \texttt{do} rules; neither policy has transition rules.
  In \emph{Childsnack}, $a$ indicates that an unserved allergic goal child exists, and $n$ counts all unserved goal children; serving decreases $n$, and GF abbreviates gluten-free.
  In \emph{Barman}, $c$ marks a cocktail goal, $h$ counts held objects, and $n$ counts unmet drink goals; both exits from \texttt{choose} require $h=0$.
  Labels are shortened for space.
}
  \label{fig:learned-policies}
\end{figure*}

\section{Analysis of Learned Indexical Policies}
\label{sec:analysis}

Figure~\ref{fig:learned-policies} shows the
Childsnack and Barman final policies. They most clearly exhibit the prompted design preferences.

\paragraph{Childsnack.}
The Childsnack policy implements a repeated serving routine with strict
priority for allergic goal children. While any allergic goal child remains
unserved, it selects one such child and enters the gluten-free branch; the
plain branch is enabled only once no such child remains. It then loads the
relevant tray and sandwich, prepares and delivers the sandwich, serves the
child, and returns the tray before selecting the next child. The modes encode
each phase, while the registers keep the selected objects consistent across
actions.

The progress measure is the number $n$ of unserved goal children.
Completing a serving routine decreases $n$, and the control flow between two
such decreases has no cycle. Since $n$ is nonnegative, the policy cannot
repeat indefinitely. Moreover, $n=0$ means that every goal child has
been served. This gives a simple correctness intuition: each iteration
completes one outstanding serving goal, ready for the next goal child.

\paragraph{Barman.}
The Barman policy follows a similar repeated routine, but its preparation phase
is more involved. It selects an unmet drink goal and fills the target shot
directly when the requested drink is not a cocktail. For a cocktail, it
selects a shaker and either reuses it if it already contains the requested
cocktail, builds the cocktail in it if it is clean and empty, or empties and
cleans it first if it contains an old shaken cocktail. Before beginning either
preparation branch, the policy releases held objects until its hands are free.
Registers keep the current order and tools available in these steps.

Here the main progress measure is the number $n$ of unmet drink goals.
Serving the selected drink decreases $n$, while the preparation steps
preserve it. The only recurrent housekeeping behavior is releasing held
objects, which strictly decreases the nonnegative count $h$ until the hands
are free. Thus the policy has nested progress: the inner release routine
cannot continue forever, and every completed outer routine reduces $n$.
When $n=0$, all drink goals have been fulfilled. SCC decomposition exposes
these two levels of progress, which is why the hybrid verifier can certify
termination even though global rule elimination alone cannot.

\section{Conclusions}

Indexical policies extend standard policies with registers for retaining
objects and operating modes for multi-phase behavior. We show that
these more expressive policies can be learned automatically. Our
counterexample-guided approach uses an LLM to construct and refine policies,
while symbolic checks and an adversary provide feedback when it fails.

We also extend structural termination to indexical policies. The resulting
hybrid verifier first applies inexpensive rule elimination within SCCs of the
mode graph and invokes complete \sieve only on the subcomponents. It
retains the guarantee of complete \sieve while avoiding its exponential graph
construction for 20 of the 21 accepted candidates. On our benchmarks, this
makes structural termination feasible.

The experimental results provide strong evidence that the approach synthesizes
correct indexical policies. We learn a structurally terminating policy for
each of the 15 benchmark domains, and these policies solve all 1,500 held-out
tasks. Their perfect coverage, compared with 1,263 tasks solved by LAMA and
1,177 by BFWS, indicates that they generalize beyond the training tasks. Although finite evaluation cannot prove
correctness, the combination of structural
termination and perfect held-out coverage is compelling evidence.

Finally, the learned policies remain interpretable: operating modes make
their procedural structure explicit, and decreasing features their termination
argument.

\section{Acknowledgements}

This work was supported by the Swedish Foundation for Strategic Research and the Wallenberg AI, Autonomous Systems and Software Program (WASP) funded by the Knut and Alice Wallenberg Foundation. Computational resources were provided by the National Academic Infrastructure for Supercomputing in Sweden (NAISS), funded by the Swedish Research Council. The research has been supported by the Alexander von Humboldt Foundation with funds from the Federal Ministry for Education and Research, Germany. This project was also funded by the German Federal Ministry of Education and Research (BMBF) and the Ministry of Culture and Science of the German State of North Rhine-Westphalia (MKW) under the Excellence Strategy of the Federal Government and the L\"{a}nder.

\nosectionappendix
\begin{toappendix}
  \apxsection{Implementation Language Specifications}
  \label{supp:implementation-specifications}

  The paper writes an indexical policy as
  $\langle\memorystates,\registers,\featurevocabulary,
  \initialmemorystate,\policyrules\rangle$. The implementation serializes the
  same controller as the sole module of a module program: its module-local
  memory states, typed registers, features, and load, policy, and do bodies are
  the corresponding objects. The two specifications reproduced next use
  $Q,\mathsf R,\Phi,$ and $\mathcal R$ for those module-local collections and use
  ``Sketch body'' for the implementation serialization of a policy-rule body.
  A paper-level omitted effect is serialized as \code{unchanged}, while a
  paper-level \(?\) is serialized by omitting that feature from the effect list.
  This paragraph fixes the notational correspondence; the specifications retain
  their complete operational and syntactic detail.

  \apxsubsection{Description-Logic Feature Syntax and Semantics}
  \label{supp:grammar}
  
\subsection{Used Symbols}

\begin{compacttable}
\begin{longtable}{>{\raggedright\arraybackslash}p{0.16\textwidth}
                  >{\raggedright\arraybackslash}p{0.78\textwidth}}
\toprule
Symbol & Meaning \\
\midrule
\endhead
\meta{X} & Syntax placeholder for the serialization of semantic entity $X$; monospaced text is literal syntax \\
$\interpretation=(\universe^{\interpretation},\cdot^{\interpretation})$ & relational structure with finite object universe $\universe^{\interpretation}$ \\
$\state$ & current planning state, represented as the set of true atoms \\
$\goal$ & goal literal set, containing positive and negative goal atoms \\
$a,b,c,d$ & objects; quoted names in fillers, one-of, and nominal constructors must name declared domain constants \\
$\atomic,\predicate$ & unary and binary predicate symbols, respectively \\
$\atom$ & nullary predicate symbol \\
$\Concept,\Concept'$ & concepts, i.e., unary queries with denotation in $2^{\universe^{\interpretation}}$ \\
$\Role,\Role'$ & roles, i.e., binary queries with denotation in $2^{\universe^{\interpretation}\times\universe^{\interpretation}}$ \\
$\Boolean,\Boolean'$ & Boolean feature expressions with truth values \\
$\Numerical,\Numerical'$ & numerical feature expressions with values in $\naturals\cup\{\infty\}$ \\
$r,o$ & register symbols; $r\in\textsf{Reg}_C$ for concept registers and $o\in\textsf{Reg}_R$ for role registers \\
$\rho_C,\rho_R$ & current concept and role register valuations in the active module context \\
$n$ & natural number, $n\in\naturals$ \\
$n_a$ & finite number of listed object constants \\
$\sem{E}$ & denotation of expression $E$ in $\interpretation$ under the current state/goal context \\
\bottomrule
\end{longtable}
\end{compacttable}

\subsection{Preliminaries}

A \emph{relational structure} is an interpretation
$\interpretation=(\universe^{\interpretation},\cdot^{\interpretation})$ with a finite, possibly empty object universe $\universe^{\interpretation}$.
Each quoted name used by an object constructor must name a declared domain
constant $a$ and denote $\sem{a}\in\universe^{\interpretation}$; problem-local
objects are not accepted in these constructors.
Each unary predicate $\atomic$ denotes a relation $\sem{\atomic}\subseteq\universe^{\interpretation}$;
each binary predicate $\predicate$ denotes a relation $\sem{\predicate}\subseteq\universe^{\interpretation}\times\universe^{\interpretation}$.

For planning, a state $\state$ and a goal literal set $\goal$ induce the available
atomic relations. State atoms define current relations, and goal literals
define signed goal relations:
\[
  \sem{\atomic_\state}=\{a\mid \atomic(a)\in \state\},\quad
  \sem{\predicate_\state}=\{(a,b)\mid \predicate(a,b)\in \state\},\quad
  \sem{\atomic_\goal^+}=\{a\mid \atomic(a)\in\goal\},\quad
  \sem{\atomic_\goal^-}=\{a\mid \neg \atomic(a)\in\goal\}.
\]
Binary goal relations $\predicate_\goal^+$ and $\predicate_\goal^-$ are defined analogously from
$\predicate(a,b)$ and $\neg \predicate(a,b)$ in $\goal$.

A \emph{concept} $\Concept$ is a unary query with denotation $\sem{\Concept}\subseteq\universe^{\interpretation}$.
A \emph{role} $\Role$ is a binary query with denotation
$\sem{\Role}\subseteq\universe^{\interpretation}\times\universe^{\interpretation}$. Boolean feature
expressions $\Boolean,\Boolean'$ denote truth values; numerical feature
expressions $\Numerical,\Numerical'$
denote nonnegative integers or $\infty$, with $n<\infty$
for every $n\in\naturals$.

Inside a module, feature expressions are additionally evaluated in a typed
register context
\[
  \kappa=(\rho_C,\rho_R),
\]
where the register valuations are partial maps
\[
  \rho_C:\textsf{Reg}_C \rightharpoonup \universe^{\interpretation},
  \qquad
  \rho_R:\textsf{Reg}_R \rightharpoonup
  (\universe^{\interpretation}\times\universe^{\interpretation}).
\]
Here $\textsf{Reg}_C$ and $\textsf{Reg}_R$ are the concept and role registers
declared by the module. A register stores one selected object or object pair;
an unbound register denotes the empty concept or role. Undeclared references
are parse errors.

The tables show canonical formatter output. Inside modules, register references
use their declared names; zero-based category-local numeric references are also
accepted, and are required for standalone Ext expressions that have no module
declarations available.

The iterated composition $(\sem{\Role})^n$ is defined by
\[
  (\sem{\Role})^0 = \{(d,d) \mid d\in\universe^{\interpretation}\},
  \qquad
  (\sem{\Role})^{n+1} = (\sem{\Role})^n \circ \sem{\Role}.
\]

Every constructor has exactly the operands displayed below; binary forms must
be nested to combine more operands. The lists in \code{c_fillers} and
\code{c_one_of} are nonempty lists of quoted domain-constant names.

\subsection{Concept Constructors}

\begin{compacttable}
\begin{longtable}{>{\raggedright\arraybackslash}p{0.18\textwidth}
                  >{\centering\arraybackslash}p{0.14\textwidth}
                  >{\raggedright\arraybackslash}p{0.28\textwidth}
                  >{\raggedright\arraybackslash}p{0.35\textwidth}}
\toprule
Name & Abstract Syntax & Concrete Syntax Schema & Semantics \\
\midrule
\endhead
Top & $\top$ & \code{(c_top)} & $\sem{\top} = \universe^{\interpretation}$  \\
Bottom & $\bot$ & \code{(c_bot)} & $\sem{\bot} = \emptyset$  \\
Atomic state concept & $\atomic_\state$ & \code{(c_atomic_state "\meta{\atomic}")} & $\sem{\atomic_\state} = \{ a \in \universe^{\interpretation} \mid \atomic(a) \in \state \}$  \\
Positive atomic goal concept & $\atomic_\goal^+$ & \code{(c_atomic_goal "\meta{\atomic}" true)} & $\sem{\atomic_\goal^+} = \{ a \in \universe^{\interpretation} \mid \atomic(a) \in \goal \}$  \\
Negative atomic goal concept & $\atomic_\goal^-$ & \code{(c_atomic_goal "\meta{\atomic}" false)} & $\sem{\atomic_\goal^-} = \{ a \in \universe^{\interpretation} \mid \neg \atomic(a) \in \goal \}$  \\
Intersection & $\Concept \sqcap \Concept'$ & \code{(c_and \meta{\Concept} \meta{\Concept'})} & $\sem{\Concept \sqcap \Concept'} = \sem{\Concept} \cap \sem{\Concept'}$  \\
Union & $\Concept \sqcup \Concept'$ & \code{(c_or \meta{\Concept} \meta{\Concept'})} & $\sem{\Concept \sqcup \Concept'} = \sem{\Concept} \cup \sem{\Concept'}$  \\
Negation & $\neg \Concept$ & \code{(c_not \meta{\Concept})} & $\sem{\neg \Concept} = \universe^{\interpretation} \setminus \sem{\Concept}$  \\
Value restriction & $\forall \Role.\Concept$ & \code{(c_all \meta{\Role} \meta{\Concept})} & $\sem{\forall \Role.\Concept} = \{ a \in \universe^{\interpretation} \mid \forall b.\,(a,b)\in\sem{\Role} \Rightarrow b\in\sem{\Concept} \}$  \\
Existential quantification & $\exists \Role.\Concept$ & \code{(c_some \meta{\Role} \meta{\Concept})} & $\sem{\exists \Role.\Concept} = \{ a \in \universe^{\interpretation} \mid \exists b.\,(a,b)\in\sem{\Role} \land b\in\sem{\Concept} \}$  \\
At-least number restriction & $\geq n\,\Role$ & \code{(c_at_least \meta{n} \meta{\Role})} & $\sem{\geq n\,\Role} = \{ a \in \universe^{\interpretation} \mid |\{ b \in \universe^{\interpretation} \mid (a,b)\in\sem{\Role} \}| \geq n \}$  \\
At-most number restriction & $\leq n\,\Role$ & \code{(c_at_most \meta{n} \meta{\Role})} & $\sem{\leq n\,\Role} = \{ a \in \universe^{\interpretation} \mid |\{ b \in \universe^{\interpretation} \mid (a,b)\in\sem{\Role} \}| \leq n \}$  \\
Exact number restriction & $= n\,\Role$ & \code{(c_exactly \meta{n} \meta{\Role})} & $\sem{= n\,\Role} = \{ a \in \universe^{\interpretation} \mid |\{ b \in \universe^{\interpretation} \mid (a,b)\in\sem{\Role} \}| = n \}$  \\
Qualified at-least restriction & $\geq n\,\Role.\Concept$ & \code{(c_at_least \meta{n} \meta{\Role} \meta{\Concept})} & $\sem{\geq n\,\Role.\Concept} = \{ a \in \universe^{\interpretation} \mid |\{ b \in \universe^{\interpretation} \mid (a,b)\in\sem{\Role} \land b\in\sem{\Concept} \}| \geq n \}$  \\
Qualified at-most restriction & $\leq n\,\Role.\Concept$ & \code{(c_at_most \meta{n} \meta{\Role} \meta{\Concept})} & $\sem{\leq n\,\Role.\Concept} = \{ a \in \universe^{\interpretation} \mid |\{ b \in \universe^{\interpretation} \mid (a,b)\in\sem{\Role} \land b\in\sem{\Concept} \}| \leq n \}$  \\
Qualified exact restriction & $= n\,\Role.\Concept$ & \code{(c_exactly \meta{n} \meta{\Role} \meta{\Concept})} & $\sem{= n\,\Role.\Concept} = \{ a \in \universe^{\interpretation} \mid |\{ b \in \universe^{\interpretation} \mid (a,b)\in\sem{\Role} \land b\in\sem{\Concept} \}| = n \}$  \\
Same-as / agreement & $\Role \doteq \Role'$ & \code{(c_same_as \meta{\Role} \meta{\Role'})} & $\sem{\Role \doteq \Role'} = \{ a \in \universe^{\interpretation} \mid \forall b.\,(a,b)\in\sem{\Role} \Leftrightarrow (a,b)\in\sem{\Role'} \}$  \\
Role-value map & $\Role \subseteq \Role'$ & \code{(c_subset \meta{\Role} \meta{\Role'})} & $\sem{\Role \subseteq \Role'} = \{ a \in \universe^{\interpretation} \mid \forall b.\,(a,b)\in\sem{\Role} \Rightarrow (a,b)\in\sem{\Role'} \}$  \\
Role fillers & $\Role:\{a_1,\ldots,a_{n_a}\}$ & \code{(c_fillers \meta{\Role} "\meta{a_1}" \(\ldots\) "\meta{a_{n_a}}")} & $\sem{\Role:\{a_1,\ldots,a_{n_a}\}} = \{ a \in \universe^{\interpretation} \mid \{\sem{a_1},\ldots,\sem{a_{n_a}}\} \subseteq \{ b \in \universe^{\interpretation} \mid (a,b)\in\sem{\Role} \} \}$  \\
One-of & $\{a_1,\ldots,a_{n_a}\}$ & \code{(c_one_of "\meta{a_1}" \(\ldots\) "\meta{a_{n_a}}")} & $\sem{\{a_1,\ldots,a_{n_a}\}} = \{\sem{a_1},\ldots,\sem{a_{n_a}}\}$  \\
Nominal & $\{a\}$ & \code{(c_nominal "\meta{a}")} & $\sem{\{a\}} = \{\sem{a}\}$  \\
Concept register & $r$ & \code{(c_register \meta{r})} & $\sem{r}=\{\rho_C(r)\}$ when bound, and $\emptyset$ otherwise  \\
\bottomrule
\end{longtable}
\end{compacttable}

\subsection{Role Constructors}

\begin{compacttable}
\begin{longtable}{>{\raggedright\arraybackslash}p{0.18\textwidth}
                  >{\centering\arraybackslash}p{0.14\textwidth}
                  >{\raggedright\arraybackslash}p{0.28\textwidth}
                  >{\raggedright\arraybackslash}p{0.35\textwidth}}
\toprule
Name & Abstract Syntax & Concrete Syntax Schema & Semantics \\
\midrule
\endhead
Universal role & $\universalrole$ & \code{(r_universal)} & $\sem{\universalrole} = \universe^{\interpretation} \times \universe^{\interpretation}$  \\
Atomic state role & $\predicate_\state$ & \code{(r_atomic_state "\meta{\predicate}")} & $\sem{\predicate_\state} = \{ (a,b) \in \universe^{\interpretation} \times \universe^{\interpretation} \mid \predicate(a,b) \in \state \}$  \\
Positive atomic goal role & $\predicate_\goal^+$ & \code{(r_atomic_goal "\meta{\predicate}" true)} & $\sem{\predicate_\goal^+} = \{ (a,b) \in \universe^{\interpretation} \times \universe^{\interpretation} \mid \predicate(a,b) \in \goal \}$  \\
Negative atomic goal role & $\predicate_\goal^-$ & \code{(r_atomic_goal "\meta{\predicate}" false)} & $\sem{\predicate_\goal^-} = \{ (a,b) \in \universe^{\interpretation} \times \universe^{\interpretation} \mid \neg \predicate(a,b) \in \goal \}$  \\
Intersection & $\Role \sqcap \Role'$ & \code{(r_and \meta{\Role} \meta{\Role'})} & $\sem{\Role \sqcap \Role'} = \sem{\Role} \cap \sem{\Role'}$  \\
Union & $\Role \sqcup \Role'$ & \code{(r_or \meta{\Role} \meta{\Role'})} & $\sem{\Role \sqcup \Role'} = \sem{\Role} \cup \sem{\Role'}$  \\
Complement & $\neg \Role$ & \code{(r_complement \meta{\Role})} & $\sem{\neg \Role} = (\universe^{\interpretation} \times \universe^{\interpretation}) \setminus \sem{\Role}$  \\
Inverse & $\Role^{-1}$ & \code{(r_inverse \meta{\Role})} & $\sem{\Role^{-1}} = \{(b,a)\in\universe^{\interpretation}\times\universe^{\interpretation} \mid (a,b)\in\sem{\Role}\}$  \\
Composition & $\Role \circ \Role'$ & \code{(r_composition \meta{\Role} \meta{\Role'})} & $\sem{\Role \circ \Role'} = \{(a,c) \mid \exists b.\,(a,b)\in\sem{\Role} \land (b,c)\in\sem{\Role'}\}$  \\
Transitive closure & $\Role^{+}$ & \code{(r_transitive_closure \meta{\Role})} & $\sem{\Role^{+}} = \bigcup_{n\geq 1}(\sem{\Role})^n$  \\
Reflexive-transitive closure & $\Role^{*}$ & \code{(r_reflexive_transitive_closure \meta{\Role})} & $\sem{\Role^{*}} = \bigcup_{n\geq 0}(\sem{\Role})^n$  \\
Role restriction & $\Role|\Concept$ & \code{(r_restriction \meta{\Role} \meta{\Concept})} & $\sem{\Role|\Concept} = \sem{\Role} \cap (\universe^{\interpretation} \times \sem{\Concept})$  \\
Identity & $\mathrm{id}(\Concept)$ & \code{(r_identity \meta{\Concept})} & $\sem{\mathrm{id}(\Concept)} = \{(d,d) \mid d\in\sem{\Concept}\}$  \\
Role register & $o$ & \code{(r_register \meta{o})} & $\sem{o}=\{\rho_R(o)\}$ when bound, and $\emptyset$ otherwise  \\
\bottomrule
\end{longtable}
\end{compacttable}

\subsection{Boolean Constructors}

\begin{compacttable}
\begin{longtable}{>{\raggedright\arraybackslash}p{0.18\textwidth}
                  >{\centering\arraybackslash}p{0.14\textwidth}
                  >{\raggedright\arraybackslash}p{0.28\textwidth}
                  >{\raggedright\arraybackslash}p{0.35\textwidth}}
\toprule
Name & Abstract Syntax & Concrete Syntax Schema & Semantics \\
\midrule
\endhead
Positive atomic state predicate & $\mathrm{holds}(\atom)$ & \code{(b_atomic_state "\meta{\atom}" true)} & $\mathrm{true}$ iff there exists an atom $\atom() \in \state$  \\
Negative atomic state predicate & $\neg\mathrm{holds}(\atom)$ & \code{(b_atomic_state "\meta{\atom}" false)} & $\mathrm{true}$ iff no current atom with predicate $\atom$ is true in the state  \\
Positive atomic goal predicate & $\mathrm{goal}(\atom)$ & \code{(b_atomic_goal "\meta{\atom}" true)} & $\mathrm{true}$ iff $\atom() \in \goal$  \\
Negative atomic goal predicate & $\neg\mathrm{goal}(\atom)$ & \code{(b_atomic_goal "\meta{\atom}" false)} & $\mathrm{true}$ iff $\neg \atom() \in \goal$  \\
Non-empty concept & $\Concept \neq \emptyset$ & \code{(b_nonempty \meta{\Concept})} & $\mathrm{true}$ iff $\sem{\Concept} \neq \emptyset$  \\
Non-empty role & $\Role \neq \emptyset$ & \code{(b_nonempty \meta{\Role})} & $\mathrm{true}$ iff $\sem{\Role} \neq \emptyset$  \\
\bottomrule
\end{longtable}
\end{compacttable}

\subsection{Numerical Constructors}

\begin{compacttable}
\begin{longtable}{>{\raggedright\arraybackslash}p{0.18\textwidth}
                  >{\centering\arraybackslash}p{0.14\textwidth}
                  >{\raggedright\arraybackslash}p{0.28\textwidth}
                  >{\raggedright\arraybackslash}p{0.35\textwidth}}
\toprule
Name & Abstract Syntax & Concrete Syntax Schema & Semantics \\
\midrule
\endhead
Concept count & $|\Concept|$ & \code{(n_count \meta{\Concept})} & $|\sem{\Concept}|$  \\
Role count & $|\Role|$ & \code{(n_count \meta{\Role})} & $|\sem{\Role}|$  \\
Role distance & $d_{\Role}(\Concept,\Concept')$ & \code{(n_distance \meta{\Concept} \meta{\Role} \meta{\Concept'})} & $\min\{n \in \naturals \mid (\sem{\Concept} \times \sem{\Concept'}) \cap (\sem{\Role})^n \neq \emptyset\}$, or $\infty$ if empty  \\
\bottomrule
\end{longtable}
\end{compacttable}

The base description-logic notation follows Appendix~1, Section~A1.2 of
\emph{The Description Logic Handbook}, edited by Franz Baader, Deborah L.
McGuinness, Daniele Nardi, and Peter F. Patel-Schneider. Registers, planning
atoms, and the concrete syntax are implementation-specific extensions.

  \apxsubsection{Module-Program Syntax and Semantics}
  
\subsection{Used Symbols}

\begin{compacttable}
\begin{longtable}{>{\raggedright\arraybackslash}p{0.16\textwidth}
                  >{\raggedright\arraybackslash}p{0.78\textwidth}}
\toprule
Symbol & Meaning \\
\midrule
\endhead
\meta{X} & Syntax placeholder for the serialization of semantic entity $X$; monospaced text is literal syntax \\
$P,\mathcal Q$ & one grounded planning task and a generalized-planning class of tasks \\
$M_P=\langle \states_P,A_P,T_P,\state_0,\goalstates\rangle$ & finite deterministic state model induced by task $P$ \\
$\states_P,\goalstates$ & reachable planning states and the subset of goal states \\
$A_P,T_P$ & ground actions and transition relation $T_P\subseteq \states_P\times A_P\times \states_P$ \\
$\state,\state',\state_0,a$ & concrete states, initial state, and ground action, as determined by context \\
$\state\xrightarrow{a}\state'$ & concrete transition from $\state$ to $\state'$ under action $a$ \\
$\policy=\langle m_0,\mathcal M\rangle$ & module program with $\mathcal M=\{M\}$ and entry symbol $m_0=m$ \\
$M=\langle m,A,\mathsf R,q_0,Q,\Phi,\mathcal R\rangle$ & sole module with symbol, reserved empty list $A=\emptyset$, registers, entry memory, memories, features, and rules \\
$m,q,q',q_0$ & module symbol and memory-state symbols, as determined by context \\
$A,\mathsf R,Q,\Phi,\mathcal R$ & reserved empty list, category-local ordered register lists, memory-state set, local-feature set, and rule set \\
$\mathbb{B},\naturals$ & boolean truth values and natural numbers; numerical values may additionally be $\infty$ \\
$\Concept,\Concept'$, $\Role,\Role'$, $\Boolean,\Boolean'$, and
$\Numerical,\Numerical'$ & concept, role, boolean, and numerical feature expressions, respectively \\
$f,f_B,f_N,f_C,f_R$ & local feature symbols, optionally distinguished by boolean, numerical, concept, or role category \\
$r,o$ & concept and role register symbols; $r$ instead denotes a rule symbol when used as a rule \\
$\rho,\rho_C,\rho_R$ & register valuation and its concept and role components \\
$\xi=(m,q,\rho,\state)$ & execution configuration with module, memory, register valuation, and planning state \\
$\mathcal C,\mathcal E$ & condition and effect lists \\
$x_i,d,(d_1,d_2),\interpretation$ & action argument feature symbol, selected object or pair, and relational interpretation used by feature expressions \\
$i$ & finite positional index \\
$n_r,n_q,n_F,n_R$ & finite numbers of registers, memory states, feature declarations, and rules, respectively \\
$n_{\mathrm{body}},n_x$ & finite numbers of alternative rule bodies and action arguments, respectively \\
\bottomrule
\end{longtable}
\end{compacttable}

\noindent\textbf{Top goal: Generality}---learn a module program that proves on
the scaled training frontier, executes beyond it, and terminates structurally
rather than merely fitting current tasks;
\textbf{Soft goal 1: Total syntactic feature complexity}---among equally
general correct programs, minimize the sum of the DL constructor-node counts
of all declared feature expressions;
\textbf{Soft goal 2: Memory-state control}---with equal
secondary priority, maximize control flow through memory states so
Boolean/numerical SCC projections stay small and the complete structural
termination proof becomes maximally efficient.

\noindent\textbf{Soft goal 3: Interpretable termination}---with equal secondary
priority, prefer rules with Do bodies over rules with Sketch bodies because
explicit Do bodies make structural termination proofs easier to interpret.

\subsection{State Models}

A planning task $P$ induces a finite deterministic state model
\[
  M_P=\langle \states_P,A_P,T_P,\state_0,\goalstates\rangle,
\]
where $\states_P$ is the set of reachable states, $A_P$ is the set
of ground actions, $T_P\subseteq \states_P\times A_P\times
\states_P$ is the transition relation, $\state_0\in \states_P$ is the
initial state, and $\goalstates\subseteq \states_P$ is the set of goal states. We
write $\state\xrightarrow{a}\state'$ for $(\state,a,\state')\in T_P$.

A generalized planning problem is a class $\mathcal Q$ of tasks with a common
vocabulary and action schemas. A module program denotes one finite-state
controller that must solve every solvable task in $\mathcal Q$.

\subsection{Module Programs}

A module program is a tuple
\[
  \policy=\langle m_0,\mathcal M\rangle,
\]
with exactly one module: $\mathcal M=\{M\}$ and $m_0=m$, where $m$ is the
symbol of $M$.

A module is a tuple
\[
  M=\langle m,A,\mathsf R,q_0,Q,\Phi,\mathcal R\rangle,
\]
where $m$ is its symbol, $A=\emptyset$ is a reserved empty list, $\mathsf R$ comprises
ordered concept- and role-register lists, $q_0\in Q$ is the entry memory state,
$Q$ is a finite set of memory states, $\Phi$ is a finite set of local features,
and $\mathcal R$ is a finite set of rules. Register, memory, feature, and rule
symbols are local to the module.

\begin{compacttable}
\begin{longtable}{>{\raggedright\arraybackslash}p{0.20\textwidth}
                  >{\raggedright\arraybackslash}p{0.36\textwidth}
                  >{\raggedright\arraybackslash}p{0.38\textwidth}}
\toprule
Form & Concrete Syntax Schema & Meaning \\
\midrule
\endhead
Program & \code{(:program (:entry \meta{m}) \meta{M})} & Declares the sole module as the entry module. \\
Module & \code{(:module (:symbol \meta{m}) (:arguments) (:registers \meta{r_1} \(\ldots\) \meta{r_{n_r}}) (:entry \meta{q}) (:memory \meta{q_1} \(\ldots\) \meta{q_{n_q}}) (:features \meta{F_1} \(\ldots\) \meta{F_{n_F}}) (:rules \meta{r_1} \(\ldots\) \meta{r_{n_R}}))} & Declares the sole finite-state controller. \\
Concept register & \code{(:concept \meta{r})} & Declares a local concept register assignable by a matching load body. \\
Role register & \code{(:role \meta{o})} & Declares a local role register assignable by a matching load body. \\
Memory & \code{(:memory \meta{q_1} \(\ldots\) \meta{q_{n_q}})} & Declares the finite control states of the module. \\
Boolean feature & \code{(:boolean (:symbol \meta{b}) (:expression \meta{\Boolean}))} & Declares a boolean feature symbol \(b\) with expression \(\Boolean\). \\
Numerical feature & \code{(:numerical (:symbol \meta{n}) (:expression \meta{\Numerical}))} & Declares a numerical feature symbol \(n\) with expression \(\Numerical\). \\
Concept feature & \code{(:concept (:symbol \meta{c}) (:expression \meta{\Concept}))} & Declares a concept feature symbol \(c\) with expression \(\Concept\). \\
Role feature & \code{(:role (:symbol \meta{f_R}) (:expression \meta{\Role}))} & Declares a role feature symbol \(f_R\) with expression \(\Role\). \\
Rule & \code{(:rule (:symbol \meta{r}) (:expression (:source-memory \meta{q}) (:target-memory \meta{q'}) \meta{\mathit{body}_1} \(\ldots\) \meta{\mathit{body}_{n_{\mathrm{body}}}}))} & Declares a control transition with one or more alternative bodies. \\
\bottomrule
\end{longtable}
\end{compacttable}

All module sections are mandatory and occur exactly in the displayed order;
\code{(:arguments)} is always empty. Only the fields shown above are semantic
fields. The single-module restriction makes only this module-level section
empty; a \code{:do} body retains its \code{:arguments} list of action-argument
features. Registers, features, and rules may be empty; memory is nonempty. A
program contains exactly one module, and every \code{:rule} expression contains
at least one body. Feature symbols are globally unique across feature
categories within a module, and rule symbols are unique. Register symbols are
unique within each category-local namespace; memory symbols are unique within
the module. Identifiers
match \code{[A-Za-z_][A-Za-z0-9_-]*}. Line comments start with \code{;}
outside quoted strings and continue to the end of the physical line.

Each body inside one \code{:rule} is an alternative transition with the same
source and target memories.

Each module may declare at most four concept registers and at most four role
registers; the two limits are independent.

\subsection{Feature Valuations}

For each task $P$, module $M$, concrete state $\state$, and register valuation
$\rho$, each feature $f\in\Phi$ has a value $f_P(\state,\rho)$. Concept, role,
boolean, and numerical expressions are defined in
the preceding subsection. Inline feature expressions may occur
only in feature declarations. Loads, conditions, effects, and action arguments
refer to declared feature symbols.

Boolean features have values in $\mathbb{B}$. Numerical features have values in
$\naturals\cup\{\infty\}$. Concept and role features denote complete sets of
objects and object pairs. In a \code{:do} body, a concept feature constrains an
action parameter by membership: every matching ground action whose object lies
in the listed denotation is a possible transition.

\subsection{Conditions and Effects}

A condition is evaluated in the current valuation at $\state$. An effect is evaluated
on a concrete transition from $\state$ to $\state'$. Every condition and effect references
a declared local feature symbol.
An empty \code{(:conditions)} section is true. Features omitted from
\code{:effects} are unconstrained; omission does not mean \code{unchanged}.
An empty effects section imposes no feature-value constraint (the special
memory-only meaning of an empty Sketch body is defined below).

\begin{compacttable}
\begin{longtable}{>{\raggedright\arraybackslash}p{0.18\textwidth}
                  >{\raggedright\arraybackslash}p{0.30\textwidth}
                  >{\raggedright\arraybackslash}p{0.46\textwidth}}
\toprule
Condition & Concrete Syntax Schema & Semantics \\
\midrule
\endhead
Positive boolean & \code{(positive \meta{b})} & $b_P(\state,\rho)=\mathrm{true}$. \\
Negative boolean & \code{(negative \meta{b})} & $b_P(\state,\rho)=\mathrm{false}$. \\
Greater than zero & \code{(greater_zero \meta{n})} & $n_P(\state,\rho)>0$. \\
Equal to zero & \code{(equal_zero \meta{n})} & $n_P(\state,\rho)=0$. \\
\bottomrule
\end{longtable}
\end{compacttable}

\begin{compacttable}
\begin{longtable}{>{\raggedright\arraybackslash}p{0.18\textwidth}
                  >{\raggedright\arraybackslash}p{0.30\textwidth}
                  >{\raggedright\arraybackslash}p{0.46\textwidth}}
\toprule
Effect & Concrete Syntax Schema & Semantics on $\state,\state'$ \\
\midrule
\endhead
Positive boolean & \code{(positive \meta{b})} & $b_P(\state',\rho)=\mathrm{true}$. \\
Negative boolean & \code{(negative \meta{b})} & $b_P(\state',\rho)=\mathrm{false}$. \\
Unchanged boolean & \code{(unchanged \meta{b})} & $b_P(\state',\rho)=b_P(\state,\rho)$. \\
Increases numerical & \code{(increases \meta{n})} & $n_P(\state',\rho)>n_P(\state,\rho)$. \\
Decreases numerical & \code{(decreases \meta{n})} & $n_P(\state',\rho)<n_P(\state,\rho)$. \\
Unchanged numerical & \code{(unchanged \meta{n})} & $n_P(\state',\rho)=n_P(\state,\rho)$. \\
\bottomrule
\end{longtable}
\end{compacttable}

\subsection{Rule Bodies}

Let $r$ be a rule with source memory $q$ and target memory $q'$. A rule body is
applicable in configuration $\xi$ only if all of its conditions hold. Bodies
inside one rule are alternatives. Load, Do, and Sketch successors use $q'$.

\begin{compacttable}
\begin{longtable}{>{\raggedright\arraybackslash}p{0.16\textwidth}
                  >{\raggedright\arraybackslash}p{0.36\textwidth}
                  >{\raggedright\arraybackslash}p{0.42\textwidth}}
\toprule
Body & Concrete Syntax Schema & Semantics \\
\midrule
\endhead
Sketch & \code{(:sketch (:conditions \meta{\mathcal C}) (:effects \meta{\mathcal E}))} & If $\mathcal E$ is nonempty, branches over every immediate transition $\state\xrightarrow{a}\state'$ satisfying $\mathcal E$. If $\mathcal E$ is empty, performs one memory-only step with $\state'=\state$. Registers are unchanged. \\
Do & \code{(:do (:conditions \meta{\mathcal C}) (:action "\meta{a}") (:arguments \meta{x_1} \(\ldots\) \meta{x_{n_x}}) (:effects \meta{\mathcal E}))} & Branches over every ground instance of schema $a$ whose objects belong to the listed concept-feature denotations and whose immediate transition satisfies $\mathcal E$. \\
Load concept & \code{(:load (:conditions \meta{\mathcal C}) (:concept \meta{f_C}) (:register (:concept \meta{r})))} & For every $d\in (f_C)_P(\state,\rho)$, sets $\rho_C(r)=d$ without changing the concrete state. \\
Load role & \code{(:load (:conditions \meta{\mathcal C}) (:role \meta{f_R}) (:register (:role \meta{o})))} & For every $(d_1,d_2)\in (f_R)_P(\state,\rho)$, sets $\rho_R(o)=(d_1,d_2)$ without changing the concrete state. \\
\bottomrule
\end{longtable}
\end{compacttable}

\subsection{Execution}

\subsection{Configurations}

An execution configuration is
\[
  \xi=(m,q,\rho,\state),
\]
where $m$ is the sole module, $q$ is the active memory state, $\rho$ maps loaded
registers to typed values, and $\state\in \states_P$ is the concrete planning state. Two
configurations are distinct if any component differs.
Initially, execution starts in
$(m,q_0,\emptyset,\state_0)$, where $q_0$ is the module's entry memory.

A rule is enabled only when its source memory is current. Load, Do, and Sketch
bodies enter its target memory and determine the remaining state and register
effects.

\subsection{Operational Semantics}

A goal state terminates immediately. Otherwise, all applicable Load, Do, and
Sketch bodies are considered together. Universal execution branches over every
load value, matching ground action, and immediate Sketch successor. Existential
execution samples one representative successor
at each choice, so seeds may produce different rollouts. Universal traversal is
the correctness semantics over all choices; existential traversal only obtains
one successful witness or one counterexample and cannot establish correctness.
Both modes consider only immediate successors; neither searches for a multi-step
endpoint satisfying a body. An applicable Load whose referenced feature is empty
and an applicable Do with no matching immediate action are incompatible. An
incompatible body contributes no successor; successors from other applicable
bodies remain available. If no body contributes a successor, this is top-level
failure at the non-goal state.

A load body must target a register declared in the enclosing module and of the
same type as the referenced feature. The selected value becomes available through
\code{(c_register r)} or \code{(r_register o)} in later expressions of the same
module execution.

\subsection{Termination}

Reaching a planning goal preempts every body and successfully terminates the
whole program. Away from a goal, the absence of any rule-body successor is
top-level failure. A maximal program trajectory is a finite or infinite sequence
of configurations generated by enabled rule bodies, immediate concrete
transitions, and loads.

The implementation checks structural termination of the sole module on a finite abstract policy
graph whose vertices combine memory states with qualitative boolean and
numerical feature valuations. Within each strongly connected component, the
Sieve algorithm repeatedly removes an edge justified by an unopposed strict
numerical increase or decrease, or an unopposed boolean change. A module is
structurally terminating when no cycle survives.

By default, the analysis permits at most ten relevant features per residual
memory component and enables incomplete preprocessing, which cheaply removes
rules already justified by local qualitative changes before the full Sieve
check. Exceeding this limit is an analysis error, not a nontermination witness.

Rule effects determine the abstract changes used by Sieve. Sketch and Do bodies
use their declared effects; unmentioned features are unconstrained. A Load
preserves features that do not reference its target register and leaves
register-dependent features unconstrained.

A module program passes the structural check iff its sole module passes. A
reported counterexample is a surviving cycle in the abstract termination graph,
not a concrete execution trace; it identifies the memory states, rules, and
feature changes that still require a ranking argument or structural redesign.

\subsection{Correctness}

A module program $\policy$ solves a task $P$ iff every maximal trajectory from
the initial configuration is finite and terminates successfully in a state
$\state\in \goalstates$. Therefore, correctness is universal over all nondeterministic choices
left by sketches, loads, actions with the same denoted action arguments, and
applicable rules. A module program solves $\mathcal Q$ iff it solves every solvable
$P\in\mathcal Q$.

\subsection*{Source}

This document follows the generalized-planning qualitative feature-rule model of
arXiv:2101.00692 and extends it with module-program control states,
registers, and concrete action bodies.

  \apxsection{Prompts}
  \label{supp:prompts}

  This section reproduces the prompt sources used in all learning sessions.
  Text in double braces is a placeholder that the orchestrator fills in; all
  other text is passed verbatim. The prompts are the same for all domains.

  \apxsubsection{Shared Rules}

  Both agents receive two rule sets at the start of their session:
  \texttt{SCOPE.md} fills the placeholder \texttt{agentic\_rules} of the
  preambles below, and \texttt{RULES.md} fills \texttt{hard\_rules}; the latter
  states the soft design preferences of the main paper.
  \texttt{INPUT\_FILES.md} precedes every list of domain and task files.

  \sourcefile{prompts}{SCOPE.md}
  \sourcefile{prompts}{RULES.md}
  \sourcefile{prompts}{INPUT_FILES.md}

  \apxsubsection{Generator Agent}

  The generator session starts with the preamble below; \texttt{syntax\_tex}
  is filled with the two specifications of Section~S\ref{supp:implementation-specifications}.
  Every generator iteration then sends the paths of the domain file, the
  training tasks, and the current policy, the failing tasks with their
  failure reports, and the instruction \texttt{PROPOSE.md}. When the same
  failure repeats, the orchestrator adds \texttt{generator\_redesign.md.j2},
  at most twice per session. A policy that does not parse is returned
  with \texttt{SYNTAX\_REPAIR.md} and the parser's error.

  \sourcefile{prompts}{generator_preamble.md.j2}
  \sourcefile{prompts}{PROPOSE.md}
  \sourcefile{prompts}{generator_redesign.md.j2}
  \sourcefile{prompts}{SYNTAX_REPAIR.md}

  \apxsubsection{Adversarial Agent}

  The adversary session starts with its preamble; each attempt then sends the
  benchmark prompt, which asks for task-generation settings.

  \sourcefile{prompts}{adversary_preamble.md.j2}
  \sourcefile{prompts}{adversary_benchmark.md.j2}

  \apxsubsection{Held-Out Task Generation}

  After learning, the held-out tasks of each domain are proposed with the
  following prompt, which shows the final policy as a frozen winner together
  with the domain, the task generator, and the training configurations.

  \sourcefile{prompts}{test_data.md.j2}

  \apxsection{Learned Indexical Policies}
  \label{supp:policies}

  This section reproduces the final indexical policies of the 15 learning
  sessions in Table~\ref{tab:learning}, as returned by synthesis and evaluated
  in the main paper.

  \apxsubsection{Barman}
  \sourcefile{policies}{barman.txt}

  \apxsubsection{Blocks-3}
  \sourcefile{policies}{blocks_3.txt}

  \apxsubsection{Blocks-4}
  \sourcefile{policies}{blocks_4.txt}

  \apxsubsection{Childsnack}
  \sourcefile{policies}{childsnack.txt}

  \apxsubsection{Delivery}
  \sourcefile{policies}{delivery.txt}

  \apxsubsection{Driverlog}
  \sourcefile{policies}{driverlog.txt}

  \apxsubsection{Ferry}
  \sourcefile{policies}{ferry.txt}

  \apxsubsection{Floortile}
  \sourcefile{policies}{floortile.txt}

  \apxsubsection{Goldminer}
  \sourcefile{policies}{goldminer.txt}

  \apxsubsection{Grid}
  \sourcefile{policies}{grid.txt}

  \apxsubsection{Gripper}
  \sourcefile{policies}{gripper.txt}

  \apxsubsection{Hiking-Bin.}
  \sourcefile{policies}{hiking_binary.txt}

  \apxsubsection{Logistics}
  \sourcefile{policies}{logistics.txt}

  \apxsubsection{Miconic}
  \sourcefile{policies}{miconic.txt}

  \apxsubsection{Satellite}
  \sourcefile{policies}{satellite.txt}
\end{toappendix}

\bibliography{abbrv,literatur,crossref,extra}

\end{document}